\pdfoutput=1
\documentclass[letterpaper]{article} 
\usepackage[preprint]{aaai2027} 
\usepackage[hyphens]{url} 
\usepackage{graphicx} 
\usepackage{natbib} 
\usepackage{caption} 
\usepackage{algorithm}
\usepackage{algorithmic}
\usepackage{booktabs}
\usepackage{amsmath}
\usepackage{amsthm}
\DeclareCaptionStyle{ruled}{labelfont=normalfont,labelsep=colon,strut=off}
\newtheorem{proposition}{Proposition}
\newtheorem{remark}{Remark}

\title{SAFER: Saturation-Aware Supervision Allocation for Feedback-Conditioned Self-Distillation}
\author{
    Yixin Bu\textsuperscript{\rm 1,\rm 2}\equalcontrib,
    Runze Xia\textsuperscript{\rm 3}\equalcontrib,
    Renzhi Wang\textsuperscript{\rm 1,\rm 2},
    Guanyun Zou\textsuperscript{\rm 1,\rm 2},
    Lin Teng\textsuperscript{\rm 1,\rm 2},\\
    Yuxuan Wang\textsuperscript{\rm 1,\rm 2},
    Renkai Hu\textsuperscript{\rm 1,\rm 2},
    Bohan Li\textsuperscript{\rm 1,\rm 2},
    Hongliang Dai\textsuperscript{\rm 1,\rm 2},
    Piji Li\textsuperscript{\rm 1,\rm 2}\corresponding
}
\affiliations{
    \textsuperscript{\rm 1}College of Artificial Intelligence, Nanjing University of Aeronautics and Astronautics, Nanjing, 211106, China\\
    \textsuperscript{\rm 2}The Key Laboratory of Brain-Machine Intelligence Technology, Ministry of Education, Nanjing, 211106, China\\
    \textsuperscript{\rm 3}The Chinese University of Hong Kong, Hong Kong, China\\
    \{sx2416068, rzhwang, zouguanyun, tenglin, yuxuanwang, yalrise0323, bhli, hongldai, pjli\}@nuaa.edu.cn,\\
    rzxia@se.cuhk.edu.hk
}

\begin{document}
\maketitle

\begin{abstract}
Self-distillation policy optimization turns a sparse verifier outcome into dense
token-level supervision by re-scoring a policy's own rollout under a
feedback-conditioned self-teacher. Its dense loss is a token-mean, assigning
every supervised position the same coefficient. We show it degrades over
training because dense self-distillation \emph{saturates its own supervision}:
as the policy sharpens and solves more rollout groups, the budget drifts onto
positions where the teacher has collapsed onto the token the policy already
chose. These positions dominate the supervised support, yet a
forced-continuation probe shows that following the teacher there yields
negligible change in verified task outcomes. Crucially, this lack of
continuation gain is not a property of certainty alone: in the small fraction
where an equally collapsed teacher \emph{overrules} the policy, the same
intervention produces substantially larger outcome gains. Motivated by this
contrast, SAFER reallocates the dense budget via a response-level evidence factor
and a token-level factor attenuating only the conjunction of teacher certainty
and teacher support for the emitted token, mean-normalized to preserve total
coefficient mass exactly. Across science domains, transfer tasks, and model
scales, SAFER consistently improves peak and final-checkpoint performance over
strong baselines---a margin unreproducible by rescaling the dense weight and
largely erased by shuffling its allocation within the support.
\end{abstract}

\section{Introduction}\label{sec:intro}

\begin{figure}[tb]
\centering
\includegraphics[width=\columnwidth]{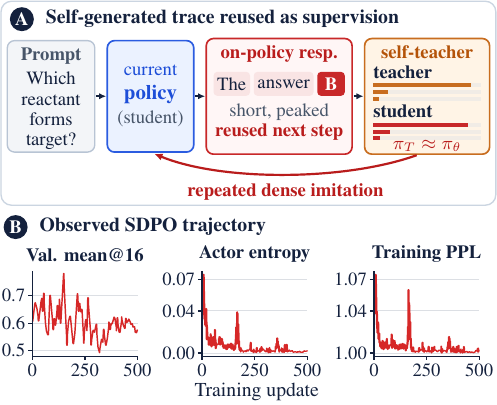}%
\caption{(A) A self-generated trace is reused as supervision: the policy's own response becomes a dense self-teacher for the next update. (B) Observed SDPO trajectory: validation peaks then degrades, actor entropy contracts, and training perplexity approaches one.}
\label{fig:intro-motivation}
\end{figure}

Reinforcement learning with verifiable rewards (RLVR) gives a language model a
trustworthy outcome signal but not a local account of which decisions produced
that outcome \citep{schulman2017ppo,shao2024deepseekmath}. Self-distillation
policy optimization (SDPO) resolves this by re-prompting the current policy with
the feedback it just received, treating the resulting distribution as a
self-teacher, and distilling its corrected next-token predictions back into the
policy \citep{hubotter2026sdpo}. Because the teacher is the student conditioned
on hindsight, no external teacher or reward model is needed and a scalar verifier
outcome becomes a dense, logit-level signal, yielding strong gains over RLVR
baselines on science, tool use, and competitive programming.

While unequal learning value across trajectories and tokens is a classical
credit-assignment question in RL, converting one outcome into thousands of
self-teacher targets introduces a distinct allocation problem: \emph{how should
the dense supervision budget be distributed across those targets?} In the base
objective the answer is implicit: the per-token divergence is aggregated as a
token-mean over a support mask, giving every supervised position the same
coefficient---a defensible default only if positions are interchangeable in
expectation. We show they are not, and that the gap widens as a direct
consequence of training through a joint drift we term \emph{supervision
saturation}. At the token level, matching a feedback-conditioned teacher
sharpens the policy and thus the self-teacher built from it, so an increasing
fraction of positions collapse onto the token the student already emitted. At
the response level, the policy solves more rollout groups over time, and once a
group is uniformly correct its dense pressure re-imitates prefixes the policy
already produces reliably. This saturation is self-reinforcing: the objective
that contracts entropy is progressively dominated by contracted positions
(Figure~\ref{fig:intro-motivation}(B), analyzed below). Prior
analysis isolates teacher sharpness globally when choosing a feedback template
\citep{hubotter2026sdpov1}, whereas that quantity varies by more than two orders
of magnitude \emph{within one response} and drifts \emph{across updates within
one run} (Appendix~A).

To examine whether saturated positions differ in downstream behavioral impact,
we run a forced-continuation probe: at a supervised prefix we replace the next
eight tokens with the teacher's choices, let the policy finish, and score the
completion with the task verifier. The same intervention shifts verified
accuracy by $+0.1$ points where the rollout group is solved and the teacher has
collapsed, versus $+13.9$ where the group is unsolved and the teacher still
resolves a genuine decision. Since collapsed positions hold $97.3\%$ of the
support and $87.6\%$ of the realized dense-signal norm, uniform averaging spends
most of its budget where following the teacher barely alters outcomes. Rather
than equating this inference-time intervention directly with training-gradient
utility, we use it to motivate which signals an allocation rule should read and
verify gradient-allocation value independently via training-time controls.
Crucially, teacher entropy alone hides a decisive distinction: a collapsed
teacher that \emph{overrules} the emitted token is a correction, which is the
purpose of conditioning on feedback. Splitting collapsed mass by teacher support
for the emitted token separates the $94.1\%$ restating the student ($+0.1$
points) from the $3.2\%$ overruling it ($+6.1$ points, $6.2\times$ enriched),
motivating a token factor that combines certainty and emitted-token support;
reading certainty alone costs $1.3$ points.

Guided by these findings, we introduce \emph{SAFER}, a saturation-aware
supervision allocation method acting at both granularities. A response-level
factor maps group-relative rollout evidence to a bounded multiplier upweighting
unsolved and outcome-varying groups over saturated ones; a token-level factor
maps the product of teacher certainty and teacher support for the emitted token
to a bounded multiplier upweighting decisions and corrections over restatements.
Their product is \emph{mean-normalized over the supervised support}, so SAFER
and SDPO assign exactly the same total coefficient mass
(Proposition~\ref{prop:budget}); thus SAFER cannot be reproduced by rescaling
$\beta$, and within-support shuffling largely erases the improvement. Across
four SciKnowEval science domains and three Qwen3 scales, SAFER improves the
science average over SDPO at every budget and size---by $+5.6$ at 1.7B ($72.2$
vs.\ $66.6$), $+2.6$ at 4B ($74.1$ vs.\ $71.5$), and $+1.8$ at 8B ($75.1$ vs.\
$73.3$) at the late budget---while improving final-checkpoint retention
(${\approx}98\%$ vs.\ $82$--$84\%$), transferring to tool use, code,
math, and general reasoning.

\section{Related Work and Preliminaries}\label{sec:prelim}

\paragraph{Related work.}
Assigning unequal learning weight across trajectories and tokens is a classical
credit-assignment problem in RL. Policy-gradient post-training with verifiable
rewards propagates one scalar per trajectory
\citep{schulman2017ppo,shao2024deepseekmath}, and subsequent work densifies or
stabilizes that signal via asymmetric clipping and unbiased normalization
\citep{yu2025dapo,liu2025drgrpo}, process reward models
\citep{lightman2023letsverify,wang2024mathshepherd}, or value-free token
advantage estimation \citep{kazemnejad2025vineppo}. SAFER instead studies
credit assignment in feedback-conditioned self-distillation
\citep{hinton2015distilling,agarwal2024gkd,gu2024minillm,snell2022contextdistill,hubotter2026sdpo},
where dense teacher targets are already available but their support composition
saturates as the policy sharpens. In autoregressive knowledge distillation,
token-adaptive methods allocate heterogeneous teaching modes or token-difficulty
weights against an external teacher \citep{zhong2024atkd,xie2026adakd}; SAFER
instead addresses a self-teacher that co-evolves and collapses with the student,
combining token-level certainty and emitted-token support with response-level
rollout evidence under exact mass preservation. In RLVR, the closest work shows
gains are carried by a high-entropy minority of forking tokens, so restricting
policy-gradient updates to the top $20\%$ of tokens by \emph{policy} entropy
matches full-gradient training \citep{wang2025eighty}, alongside analyses of
entropy collapse \citep{cui2025entropy}. SAFER differs on four axes: it reads the \emph{teacher} defining the target
rather than the policy being updated, scores each position by \emph{certainty
and teacher support for the emitted token} rather than entropy alone, acts on
the dense divergence, and \emph{reallocates softly with preserved mass} rather
than hard-masking a fixed fraction. Difficulty reweighting
\citep{yu2025dapo,kimi2025k15} provides the closest response-level comparison,
using one prompt-level pass-rate multiplier constant within each group and
response.

\paragraph{Feedback-conditioned dense self-distillation.}
For each prompt $x_j$ in a batch, the policy $\pi_\theta$ samples a rollout
group $\{y_i\}_{i=1}^{G}$ with verifier pass rate $p_j\in[0,1]$; a group is
\emph{uniformly correct} when $p_j=1$, \emph{uniformly wrong} when $p_j=0$, and
\emph{outcome-varying} when $0<p_j<1$. Each response $y_i$ receives
group-centered advantages $A_{i,t}$ and environment feedback $f_i$ (a verifier
outcome, execution trace, or successful sibling). Re-prompting with $f_i$ forms
the detached self-teacher $\pi_T(\cdot \mid x_j, y_{i,<t}, f_i) :=
\pi_\theta(\cdot \mid \mathrm{reprompt}(x_j, f_i), y_{i,<t})$. Writing
$m_{i,t}\in\{0,1\}$ for the base support mask, $M=\sum_{i,t}m_{i,t}\ge1$ for
the support size, and $D_{i,t}$ for the per-token divergence---defaulting to
reverse KL, $D_{\mathrm{KL}}(\pi_\theta(\cdot\mid x_j,y_{i,<t})\,\|\,
\pi_T(\cdot\mid x_j,y_{i,<t},f_i))$, with forward KL and Jensen--Shannon
ablated in Appendix~K---the dense branch is a token-mean
minimized jointly with the unchanged clipped policy-gradient loss
$\mathcal{L}_{\mathrm{RL}}$:
\begin{equation}
\mathcal{L}_{\mathrm{dense}}
=\frac{1}{M}\sum_{i,t} m_{i,t} D_{i,t},
\quad
\mathcal{L}_{\mathrm{base}}
=\mathcal{L}_{\mathrm{RL}}+\beta\,\mathcal{L}_{\mathrm{dense}}.
\label{eq:dense}
\end{equation}
Both terms are losses minimized jointly with $\beta>0$, and masked means equal
$0$ on empty support (Appendix~D.4). Equation~\eqref{eq:dense} is our
sole intervention point: $\mathcal{L}_{\mathrm{RL}}$, $\pi_T$, $D$, $m$, and
$\beta$ keep their base settings. Because it assigns every supervised position
the same share $1/M$ regardless of rollout state or teacher concentration,
uniform allocation becomes a moving target as the supervised support drifts.

\section{Supervision Saturation}\label{sec:saturation}

\begin{figure}[tb]
\centering
\includegraphics[width=\columnwidth]{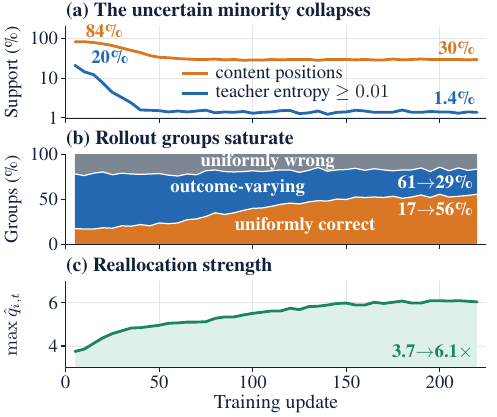}
\caption{Saturation drift over the diagnostic run; note the logarithmic axis in
(a). (a) Positions whose teacher remains uncertain ($h_{i,t}\ge0.01$) fall from
$20\%$ to $1.4\%$ of the supervised support and content positions from $84\%$ to
$30\%$. (b) Uniformly correct groups rise from $17\%$ to $56\%$ as outcome-varying
groups fall from $61\%$ to $29\%$. (c) The largest coefficient SAFER assigns grows
from $3.7$ to $6.1$ times the uniform one, so the reallocation strengthens as
saturation advances, with no schedule.}
\label{fig:drift}
\end{figure}

\begin{table}[tb]
\centering
\small
\setlength{\tabcolsep}{3pt}
\begin{tabular}{lccccc}
\toprule
Region & share & enr. & signal & pref. & $\Delta$ pass \\
\midrule
collapsed, restating & 94.1\% & 0.72 & 67.5\% & 3{,}942 & $+0.1\pm0.9$ \\
collapsed, overruling & 3.2\% & 6.20 & 20.1\% & \phantom{0}240 & $\mathbf{+6.1\pm2.4}$ \\
teacher uncertain & 2.7\% & 4.66 & 12.4\% & 8{,}455 & $+3.3\pm0.9$ \\
\bottomrule
\end{tabular}
\caption{The collapsed bin split by whether the teacher's mode is the token the
policy emitted (\emph{restating}) or a different one (\emph{overruling}), with the
diffuse remainder for reference. \emph{share} and \emph{signal} are shares of
supervised positions and of realized dense-signal norm, \emph{enr.}\ their ratio,
\emph{pref.}\ the number of probe prefixes, and the last column carries $95\%$
half-widths. The two collapsed rows sum to the $97.3\%$ and $87.6\%$ below, and
the branches differ by $6.0$ points against half-widths of $0.9$ and $2.4$.}
\label{tab:inform}
\end{table}

We instrument a full base-method run---Qwen3-1.7B on Materials---logging
per-update actor and teacher entropy $h_{i,t}$, rollout-group composition,
\emph{structural positions} (EOS, punctuation, and fixed template markers), and
per-position \emph{realized dense-signal norm} (the logged dense-branch update
magnitude at each token) across $24{,}246$ sampled supervised positions per
logged update. All measurements use the unmodified token-mean
objective~\eqref{eq:dense} (Appendices~C--H);
Appendices~E.3 and~K confirm the same saturation
pattern across 1.7B--8B scales and all four science domains.

\paragraph{The supervised support saturates.}
Actor entropy contracts $37$-fold and mean response length completes $93\%$ of its
fall from $235$ to $54$ tokens within the first quarter of training, while
validation peaks at update $150$ before losing $16$ points: the contraction
finishes well before validation degrades, the ordering a mechanism that first
changes what is supervised and only later what is learned would produce.
Figure~\ref{fig:drift} measures the drift at both granularities and the magnitudes
are severe. At the token level the uncertain minority falls from $20\%$ of the
support to $1.4\%$, so $98.6\%$ of positions end the run facing a teacher that is
effectively a point mass, while content positions fall from $84\%$ to $30\%$
because the per-response count of formatting tokens is fixed by the template while
length collapses, which arithmetically forces scaffolding to dominate. At the
response level, outcome-varying groups---in which the dense branch can contrast a
successful sibling against a failed one---fall from $61\%$ to $29\%$ and uniformly
correct groups rise from $17\%$ to $56\%$. Both trends follow from successful
optimization rather than from a pathology of one run: sharpening the policy reduces
teacher entropy, because the teacher is the sharpened policy under extra context,
and improving accuracy produces more uniformly correct groups. The budget
follows mechanically, as each position's share depends only on $M$.

\paragraph{The uniform budget follows the drift.}
Saturated positions would be harmless if $D_{i,t}$ were itself negligible there.
For every cell of the joint partition by rollout state and teacher entropy we
measure its share of supervised positions and its share of logged dense-signal
norm; the ratio is that cell's \emph{enrichment}. Enrichment in the saturated bin
is $0.90$, so those positions are mildly \emph{under}-represented per token---but
because they hold $97.3\%$ of the support they still absorb $87.6\%$ of all
realized norm, while the three bins between $0.05$ and $2$ nats are enriched
$4.8$ to $6.8\times$ per token yet hold $1.5\%$ of the support and receive
$7.9\%$ of the norm. Saturated supervision is therefore the dominant term in both
the explicit budget and the realized gradient, by sixty-five to one in the first
and eleven to one in the second. Enrichment also varies along the response axis,
from $4.5\times$ for already-solved groups to $6.0\times$ for under-performing
siblings, so SAFER uses both axes.

\paragraph{Continuation impact under uniform allocation.}
Where the budget goes does not by itself show that it is misplaced, so we probe
downstream behavioral impact via forced continuation. At a sampled supervised
prefix $y_{i,<t}$ we replace the next $k=8$ tokens with the greedy choices of
$\pi_T(\cdot\mid x_j, y_{i,<t}, f_i)$, let the policy finish, and score the
completion against a policy-only control from the identical prefix. Over
$12{,}637$ prefixes from $714$ prompt clusters, forcing teacher tokens shifts
verified pass rate by $+0.3$ points (95\% CI $[-0.6,+1.2]$) below $0.01$ nats,
rising to $+7.2$ ($[+4.6,+9.8]$) in $[1,2)$ before declining to $+3.6$ above
$2$, where the teacher no longer commits (preserving this ordering for
$k\in\{4,8,16\}$, content-only tokens, and sampled teacher continuations;
Appendix~H). Even at its $+1.2$ upper bound, the collapsed bin
returns $30$--$70\times$ less pass-rate gain per unit of realized norm than the
$[0.05,2)$ bins ($87.6\%$ vs.\ $7.9\%$ of norm). Stratified jointly by rollout
state, the two axes compound from $+0.1$ points (solved group, collapsed
teacher) to $+13.9$ (unsolved group, diffuse teacher). Because this probe
intervenes on generated tokens at inference time---and is near a no-op where
the teacher restates the student---it measures local continuation impact rather
than individual training-gradient utility; we use it to motivate allocation
signals and test gradient-allocation value via training-time controls.

\paragraph{Certainty, emitted-token support, and value.}
Three distinct quantities are in play: \emph{teacher certainty} (measured by
$h_{i,t}$), \emph{teacher support for the emitted token} (measured by
$\alpha_{i,t}=\pi_T(y_{i,t}\mid x_j,y_{i,<t},f_i)$), and \emph{supervision
value}, on which the probe and enrichment offer partial handles. Importantly,
$\alpha_{i,t}$ evaluates the teacher's probability of the student's sampled
token rather than comparing full distributions $\pi_T$ and $\pi_\theta$; if
identical concentrated policies occasionally sample a tail token, $\alpha_{i,t}$
is small yet the KL gradient already vanishes, while substituting full
teacher--student divergence performs slightly worse
(Appendix~J). Crucially, a teacher collapsed onto a token
the policy did \emph{not} emit is a decisive correction. Table~\ref{tab:inform}
splits the collapsed bin accordingly: $94.1\%$ of the support restates the
student's choice (enrichment $0.72$, $67.5\%$ of norm, $+0.1$ probe points),
whereas the $3.2\%$ overruling it is enriched $6.20\times$, absorbs $20.1\%$ of
norm, and yields $+6.1$ points at the \emph{lowest} entropies in the run. Thus
the low-yield majority is the conjunction of certainty and emitted-token
support, not certainty alone; gating on certainty alone would attenuate
overruling corrections as hard as restatements. Finally, among verifier-valid
sibling teachers for the same prompt, pairwise Jensen--Shannon divergence is
$+0.135$ higher at high- than at low-entropy positions (95\% CI
$[0.078,0.184]$), showing verifier validity fixes the outcome rather than the
local distribution. SAFER therefore reallocates the existing budget softly
using both granularities and the conjunction of certainty and emitted-token
support.

\section{SAFER}\label{sec:safer}

\begin{figure*}[t]
\centering
\includegraphics[width=\textwidth]{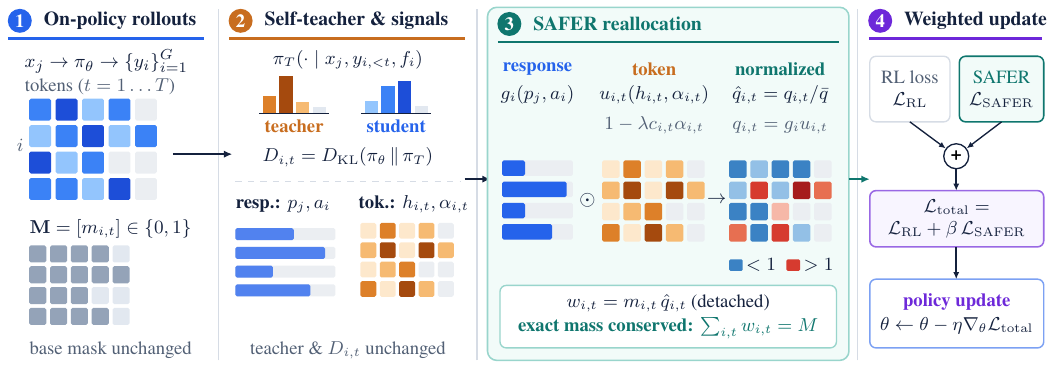}
\caption{SAFER within one update. Stages 1--2 are unchanged: the support mask
$\mathbf{M}$, self-teacher $\pi_T$, divergence $D_{i,t}$, group pass rate $p_j$,
masked advantage $a_i$, teacher entropy $h_{i,t}$, and teacher support
$\alpha_{i,t}$ for the emitted token are all read from quantities the base
method already forms. Stage 3 is the entire intervention: $g_i$ is broadcast
across positions and multiplied by $u_{i,t}$ to form $q_{i,t}$, normalized by
its masked mean $\bar q$ into $\hat q_{i,t}$, and intersected with $\mathbf{M}$.
Blue cells receive less than the uniform coefficient ($<1$) and red cells more
($>1$), with total mass conserved exactly (Proposition~\ref{prop:budget}).}
\label{fig:overview}
\end{figure*}

Figure~\ref{fig:overview} places SAFER inside one update: the teacher, the
divergence and the support mask are all constructed first, and SAFER acts only on
the aggregation that follows. Three requirements constrain it
(Appendix~D.1). It must \textbf{preserve scale}, because any
reweighting that changes the total coefficient mass changes the effective dense
coefficient and confounds its effect with $\beta$; it must be \textbf{soft and
strictly positive}, because low teacher entropy marks both structural positions and
genuine consolidated knowledge, which hard masking discards irrecoverably; and it
must add \textbf{no machinery}, reading only the advantage, the teacher entropy and
the teacher's probability of the emitted token, all of which the base method
already forms. Coefficients are detached before multiplying the divergence, since a
differentiable coefficient would let the objective reduce its loss by lowering
$q_{i,t}$ instead of $D_{i,t}$, costing $3.2$ points (Appendix~K).

\subsection{Response-Level Evidence Factor}\label{sec:response}

The measured ordering of the four rollout states has a single explanation: a
response is worth supervising densely to the extent that the feedback carries
something the policy does not already produce. That is a saturation statement at
the response level, parallel to teacher entropy at the token level, and it
decomposes into a group term and a sibling term. The group term reads the
rollout-group pass rate $p_j$: a group with $p_j=1$ is solved, its feedback
confirms what the policy did, and the probe measures $+0.1$ to $+2.4$ points,
while a group with $p_j=0$ is unsolved, its feedback is the only account the
policy has of why, and the probe measures up to $+13.9$. The sibling term reads
the masked mean advantage $a_i=M_i^{-1}\sum_t m_{i,t}A_{i,t}$ with
$M_i=\sum_t m_{i,t}$, computed under the same mask as the dense objective so that
it summarizes the positions that will actually receive supervision. Because
$A_{i,t}$ is group-centered, $a_i$ locates a response relative to its siblings,
and within an outcome-varying group it is the \emph{under}-performing sibling
whose teacher has been handed a correct sibling to contrast against---which is why
the probe records $+11.0$ points for $a_i<0$ against $+5.5$ for $a_i>0$ in the
same band. SAFER therefore combines a group factor with a bounded correction
potential into the response factor
\begin{equation}
\begin{aligned}
\nu_j &= 1-p_j, \qquad r_i = \sigma\!\left(-a_i/T_a\right),\\
g_i &= w_{\min} + (1-w_{\min})\,\nu_j\,r_i \;\in\; [w_{\min},\,1).
\end{aligned}
\label{eq:evidence}
\end{equation}
At the settings used throughout this gives $g_i=0.20$ for every member of a solved
group, $0.31$ and $0.49$ for the successful and failed siblings of an evenly split
group, and $0.60$ for an unsolved group---the same order as the probe. A solved
group collapses to the floor for all $G$ of its members, so the factor declines to
invent a sibling distinction the outcome evidence does not support; an unsolved
group, where $a_i$ is identically zero and no sibling contrast exists, still
receives $0.60$ rather than being starved, preserving the
environment-feedback-only regime in which \citet{hubotter2026sdpo} report their
largest gains. Because $\nu_j\in[0,1]$ and $r_i\in(0,1)$ the bound holds without
clipping.

\subsection{Token-Level Saturation Factor}\label{sec:token}

Saturation at a position is the conjunction of two properties and SAFER reads one
term for each. Teacher certainty is measured by the entropy $h_{i,t}$ of the
feedback-conditioned teacher already used to build the target, and teacher
support for the emitted token is that teacher's probability
$\alpha_{i,t}=\pi_T(y_{i,t}\mid x_j,y_{i,<t},f_i)$ of the token the policy
emitted, read off the same distribution. The token factor attenuates only their
product,
\begin{equation}
u_{i,t}=1-\lambda\,c_{i,t}\,\alpha_{i,t} \;\in\; (1-\lambda,\,1],
\quad
c_{i,t}=\sigma\!\left(\frac{\tau_H-h_{i,t}}{s_H}\right),
\label{eq:uit}
\end{equation}
with $\tau_H$ locating the collapsed region, $s_H$ setting the transition width,
and $\lambda\in(0,1)$ bounding the maximum attenuation so the factor stays
strictly positive without a clipping operator. The conjunction separates
attenuating the least from attenuating the most valuable region of the support: a
collapsed teacher that overrules the student has $c_{i,t}\approx1$ and
$\alpha_{i,t}\approx0$, so $u_{i,t}\approx1$ and it keeps essentially the full
coefficient even though its entropy is the lowest in the run. Replacing
$c_{i,t}\alpha_{i,t}$ by $c_{i,t}$ alone---the gate the entropy measurements would
suggest on their own---leaves that region with $3.2\times$ less of the normalized
budget and costs $1.3$ points, while substituting the student's entropy for the
teacher's costs $1.5$: the teacher is the distribution that defines the target.
Because $94.1\%$ of the support is both collapsed and teacher-supported, the
token factor drives the bulk of the reallocation, with a $3.6$-fold span bounded
by $1/(1-\lambda)=4$ that together with the response factor puts $\hat q_{i,t}$
between $0.57$ and $6.10$. Appendix~D.2 records the remaining
properties, among them that at the reported $\tau_H$ and $s_H$ the certainty term
is closer to an indicator than a ramp, so the continuous quantity that matters is
$\alpha_{i,t}$.

\begin{table*}[t]
\centering
\small
\setlength{\tabcolsep}{3.5pt}
\begin{tabular}{l*{15}{c}}
\toprule
& \multicolumn{3}{c}{Chemistry}
& \multicolumn{3}{c}{Physics}
& \multicolumn{3}{c}{Biology}
& \multicolumn{3}{c}{Materials}
& \multicolumn{3}{c}{Science Avg.} \\
\cmidrule(lr){2-4}
\cmidrule(lr){5-7}
\cmidrule(lr){8-10}
\cmidrule(lr){11-13}
\cmidrule(lr){14-16}
& E & M & L
& E & M & L
& E & M & L
& E & M & L
& E & M & L \\
\midrule

\textbf{Qwen3-1.7B Base}
& \multicolumn{3}{c}{41.5}
& \multicolumn{3}{c}{51.2}
& \multicolumn{3}{c}{31.5}
& \multicolumn{3}{c}{49.0}
& \multicolumn{3}{c}{43.3} \\

+ GRPO
& 56.9 & 68.0 & 71.6
& 54.4 & 60.9 & \textbf{66.5}
& 38.9 & 44.0 & 44.5
& 66.7 & \textbf{78.9} & \textbf{79.2}
& 54.2 & 62.9 & 65.4 \\

+ SDPO
& 68.7 & 70.6 & 76.7
& 56.1 & 60.6 & 60.6
& \textbf{57.5} & 57.5 & 57.5
& \textbf{67.4} & 71.5 & 71.5
& 62.4 & 65.1 & 66.6 \\

+ SAFER
& \textbf{71.1} & \textbf{75.6} & \textbf{78.5}
& \textbf{60.2} & \textbf{65.5} & 65.5
& 56.9 & \textbf{59.8} & \textbf{69.2}
& 66.2 & 71.3 & 75.8
& \textbf{63.6} & \textbf{68.0} & \textbf{72.2} \\

\midrule

\textbf{Qwen3-4B Base}
& \multicolumn{3}{c}{42.5}
& \multicolumn{3}{c}{59.8}
& \multicolumn{3}{c}{31.3}
& \multicolumn{3}{c}{60.9}
& \multicolumn{3}{c}{48.6} \\

+ GRPO
& 47.0 & 67.7 & 71.0
& 62.1 & 66.0 & 66.0
& 37.0 & 49.0 & 57.8
& 68.3 & 78.2 & \textbf{81.7}
& 53.6 & 65.2 & 69.1 \\

+ SDPO
& 69.1 & 79.7 & 79.7
& \textbf{67.0} & 68.4 & 68.4
& \textbf{57.2} & 59.9 & 60.0
& 67.5 & 77.9 & 77.9
& 65.2 & 71.5 & 71.5 \\

+ SAFER
& \textbf{69.2} & \textbf{82.2} & \textbf{82.2}
& 66.6 & \textbf{68.8} & \textbf{70.0}
& 47.6 & \textbf{64.9} & \textbf{64.9}
& \textbf{78.9} & \textbf{78.9} & 79.4
& \textbf{65.6} & \textbf{73.7} & \textbf{74.1} \\

\midrule

\textbf{Qwen3-8B Base}
& \multicolumn{3}{c}{42.0}
& \multicolumn{3}{c}{60.5}
& \multicolumn{3}{c}{31.2}
& \multicolumn{3}{c}{61.8}
& \multicolumn{3}{c}{48.9} \\

+ GRPO
& 60.0 & 73.5 & 76.5
& 63.0 & 69.8 & 71.2
& 44.0 & 58.0 & 63.0
& 72.0 & 78.5 & \textbf{79.5}
& 59.8 & 70.0 & 72.5 \\

+ SDPO
& 69.8 & 79.8 & 80.5
& 67.8 & 70.2 & 70.2
& \textbf{55.5} & 62.0 & 64.0
& 68.5 & 78.0 & 78.5
& 65.4 & 72.5 & 73.3 \\

+ SAFER
& \textbf{70.5} & \textbf{81.8} & \textbf{82.5}
& \textbf{68.8} & \textbf{70.8} & \textbf{72.0}
& 54.5 & \textbf{65.5} & \textbf{67.5}
& \textbf{78.5} & 77.8 & 78.2
& \textbf{68.1} & \textbf{74.0} & \textbf{75.1} \\

\bottomrule
\end{tabular}
\caption{Time-budgeted peak validation performance ($\mathrm{mean@16}$, three-seed
mean) on four science tasks. For Qwen3-1.7B, E/M/L denote $1$, $2.5$, and $5$
wall-clock training hours; for Qwen3-4B and Qwen3-8B, they denote $1$, $5$, and
$10$ hours. Each entry is the best trailing five-evaluation validation mean
within the corresponding time limit. Science Avg.\ is the unweighted mean across
the four domains, and bold marks the best value per model size and budget.}
\label{tab:main}
\end{table*}

\begin{figure*}[t]
\centering
\includegraphics[width=\textwidth]{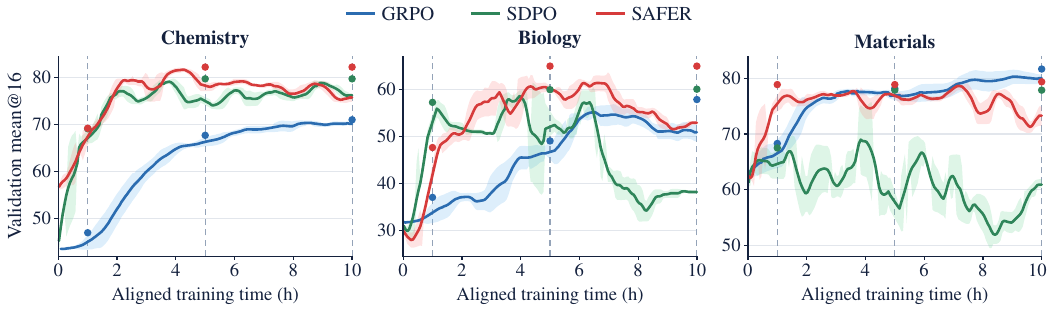}
\caption{Qwen3-4B validation trajectories on Chemistry, Biology, and Materials
over aligned wall-clock training time. Dots mark the E/M/L peak values reported
in Table~\ref{tab:main}.}
\label{fig:curves}
\end{figure*}

\subsection{Scale-Preserving Reallocation}\label{sec:realloc}

The two factors form a per-position field $q_{i,t}=g_i\,u_{i,t}$ with masked mean
$\bar q=M^{-1}\sum_{i,t}m_{i,t}q_{i,t}$, which is normalized and intersected with
the base support to give the coefficients $w_{i,t}=m_{i,t}\hat q_{i,t}$,
$\hat q_{i,t}=q_{i,t}/\bar q$. The reallocated dense objective and the complete
update are
\begin{equation}
\mathcal{L}_{\mathrm{SAFER}}
=\frac{1}{M}\sum_{i,t} w_{i,t} D_{i,t},
\quad
\mathcal{L}_{\mathrm{total}}
=\mathcal{L}_{\mathrm{RL}}+\beta\,\mathcal{L}_{\mathrm{SAFER}}.
\label{eq:total}
\end{equation}

\begin{proposition}[Budget preservation]
\label{prop:budget}
Let $m$ be any mask with $M=\sum_{i,t}m_{i,t}\ge1$ and let $q$ be any field
strictly positive on $\{m_{i,t}=1\}$, so that $\bar q>0$. Then
$\sum_{i,t} w_{i,t}=M=\sum_{i,t} m_{i,t}$. Consequently
$\mathcal{L}_{\mathrm{SAFER}}$ and $\mathcal{L}_{\mathrm{dense}}$ are convex
combinations of $\{D_{i,t}\}$ over the same support with the same total weight,
satisfy the same bound $0\le\mathcal{L}\le\max_{m_{i,t}=1}D_{i,t}$, and coincide
exactly whenever $D_{i,t}$ is constant on the support.
\end{proposition}

The proof is immediate (Appendix~D.3), and since
$u_{i,t}>1-\lambda>0$ and $g_i\ge w_{\min}>0$ its hypothesis holds at every
setting reported here. Proposition~\ref{prop:budget} guarantees exact
coefficient-mass conservation rather than gradient utility directly: because the
coefficient sum is fixed, no choice of $\beta$ reproduces SAFER's objective. It
does \emph{not} imply unchanged realized gradient norms, since the coefficients
correlate with per-position signal norm by design; on the late-training support
the weighted norm is $1.15\times$ uniform, far too small to explain the
$5.9$-point 8B diagnostic margin when a $2\times$ change in $\beta$ costs $3.9$
(Appendix~E.6). Nor does preserving the total fix the assignment,
which our within-support shuffling control tests
directly. Appendices~D.4 and~I detail both points
and plot the factors; Algorithm~1 (Appendix~D)
replaces one aggregation call, adding $+0.7\%$ step time and zero memory
cost.

\section{Experiments}\label{sec:exp}

\subsection{Setup}\label{sec:setup}

We train and evaluate on the four undergraduate-level science reasoning subsets
of SciKnowEval---Chemistry, Physics, Biology, and Materials
\citep{feng2024sciknoweval}---with identical prompt templates, verifiers, and
train/validation splits across methods. The metric is $\mathrm{mean@16}$
(validation accuracy averaged over $16$ sampled responses per question),
evaluated on an update-indexed checkpoint grid every five updates. Following
\citet{hubotter2026sdpo}, Table~\ref{tab:main} reports the best trailing
five-evaluation validation mean within aligned \emph{wall-clock training
budgets} E/M/L on identical hardware ($1/2.5/5$\,h at 1.7B; $1/5/10$\,h at 4B
and 8B), reducing single-evaluation noise (${\approx}0.9$ points). Because
response length varies across methods under a common wall-clock limit, realized
update and token counts are not constrained to be identical. Stability,
per-seed variability, allocation controls, ablations, and transfer analyses use
a separate controlled three-seed \emph{diagnostic protocol} whose trajectories
extend past the 4B/8B wall-clock limits (Appendices~E.1, L), so its absolute
scores are reported alongside their own matched baselines rather than mixed with
Table~\ref{tab:main}. All runs start from Qwen3-1.7B, 4B, or 8B base checkpoints
\citep{yang2025qwen3} and compare Base, GRPO with asymmetric clipping and
unbiased length normalization
\citep{shao2024deepseekmath,yu2025dapo,liu2025drgrpo}, SDPO
\citep{hubotter2026sdpo}, and SAFER. Dense methods share the identical teacher
construction, divergence, support mask, and $\beta=1.0$, running on $8\times$
H100 80\,GB with verl \citep{sheng2025verl} ($G=8$ rollouts, $64$ prompts per
update, one gradient step per batch, reverse KL over top-$64$ teacher logits
with a tail term). SAFER fixes $T_a=1.0$, $w_{\min}=0.2$, $\tau_H=0.05$,
$s_H=0.01$, and $\lambda=0.75$ across all tasks and scales (selected once on
1.7B Materials), while baselines receive the hyperparameter search in
Appendix~K. All configurations run across three seeds (Appendices~E.1--L).

\subsection{Results}\label{sec:main}

\paragraph{Main comparison.}
SAFER improves the science average over SDPO at all three budgets and all three
model sizes (Table~\ref{tab:main}), with late-budget margins of $+5.6$ at 1.7B
($72.2$ vs.\ $66.6$), $+2.6$ at 4B ($74.1$ vs.\ $71.5$), and $+1.8$ at 8B
($75.1$ vs.\ $73.3$). Margins grow with budget at 1.7B and 4B, while at 8B the
E/M/L margins are $+2.7$, $+1.5$, and $+1.8$. Against outcome-only GRPO, dense
methods are close overall at 1.7B (GRPO leads on Physics and Materials), while
SAFER outperforms GRPO in late science average by $+5.0$ at 4B ($74.1$ vs.\
$69.1$) and $+2.6$ at 8B ($75.1$ vs.\ $72.5$), leading on Chemistry, Physics,
and Biology while GRPO remains higher on late-budget Materials ($81.7$ vs.\
$79.4$ at 4B; $79.5$ vs.\ $78.2$ at 8B). Examining boundary cases clarifies
where reallocation helps less: on 4B Biology, SAFER trails SDPO at the 1\,h E
budget ($47.6$ vs.\ $57.2$) due to slower early sharpening before overtaking it
by M/L ($64.9$ vs.\ $60.0$; Figure~\ref{fig:curves}), whereas Materials is the
least collapsed domain (Appendix~K) with the smallest dense headroom
over GRPO (Appendix~E.2).

\begin{table}[tb]
\centering
\small
\setlength{\tabcolsep}{3.0pt}
\begin{tabular}{lcccc}
\toprule
\multicolumn{5}{l}{\textit{(a) Final-checkpoint 3-seed $\mathrm{mean@16}\pm\mathrm{s.d.}$ and retention}}\\
Method & 1.7B & 4B & 8B & Ret.\ (\%) \\
\midrule
GRPO  & $62.8\!\pm\!0.9$ & $66.1\!\pm\!1.0$ & $68.4\!\pm\!1.1$ & 96.0--97.1 \\
SDPO  & $55.1\!\pm\!1.6$ & $60.3\!\pm\!1.7$ & $60.9\!\pm\!1.9$ & 82.0--84.3 \\
SAFER & $\mathbf{67.9\!\pm\!0.7}$ & $\mathbf{73.9\!\pm\!0.8}$ & $\mathbf{78.6\!\pm\!0.8}$ & \textbf{97.8--98.0} \\
\midrule
\multicolumn{5}{l}{\textit{(b) Diagnostic allocation controls and ablations (Peak Avg.)}}\\
\multicolumn{3}{l}{Configuration} & 1.7B & 8B \\
\midrule
\multicolumn{3}{l}{SDPO (best of $64\times$ $\beta$ sweep, $\beta{=}1$)} & 66.6 & 74.3 \\
\multicolumn{3}{l}{\quad $+$ $g_i$ only (response factor)} & 68.1 & 77.2 \\
\multicolumn{3}{l}{\quad $+$ $u_{i,t}$ only (token factor)} & 68.4 & 77.6 \\
\multicolumn{3}{l}{\quad $+$ both, unnormalized} & 68.6 & 78.4 \\
\multicolumn{3}{l}{\quad $+$ SAFER (full, normalized)} & \textbf{69.4} & \textbf{80.2} \\
\multicolumn{3}{l}{\quad \dots\ weights shuffled within support} & 66.9 & 74.6 \\
\multicolumn{3}{l}{\quad \dots\ token factor sign-inverted} & 64.1 & 70.8 \\
\multicolumn{3}{l}{\quad \dots\ certainty only (no $\alpha_{i,t}$)} & 68.1 & 77.3 \\
\bottomrule
\end{tabular}
\caption{Diagnostic stability, allocation controls, and ablations (three-seed
science average; Appendices~E.5--E.9). (a) Final
checkpoint accuracy and peak retention range across scales. (b) Peak accuracy
under $\beta$-sweep, component ablations, shuffling, sign inversion, and
certainty-only gating.}
\label{tab:main-diag}
\end{table}

\paragraph{Saturation, scale, and stability.}
Saturation deepens with capacity: across 1.7B to 8B on the diagnostic
checkpoints, uniformly correct groups rise from $54\%$ to $69\%$,
collapsed-to-uncertain positions from $82{:}1$ to $166{:}1$, and the collapsed,
teacher-supported share from $95.5\%$ to $97.0\%$. While wall-clock peak margins
in Table~\ref{tab:main} narrow with scale due to headroom and fewer updates per
hour, under the fixed-trajectory diagnostic protocol SAFER's margin grows with
saturation from $+2.8$ at 1.7B ($69.4\pm0.7$ vs.\ $66.6\pm1.5$) to $+5.9$ at 8B
($80.2\pm0.9$ vs.\ $74.3\pm1.6$; Appendix~L). Moreover, peak
scores understate stability: Figure~\ref{fig:curves} shows SDPO degrading
sharply after its peak on 4B Biology and Materials while SAFER stays stable.
Across all three scales (Table~\ref{tab:main-diag}(a)), SDPO retains only
$82.0\%$--$84.3\%$ of its peak, losing $11.2$--$13.4$ points by the final
checkpoint, whereas SAFER retains $97.8\%$--$98.0\%$ with the lowest seed
variance, widening its final-checkpoint advantage to $+12.8$ (1.7B), $+13.6$
(4B), and $+17.7$ (8B). On a disjoint 8B held-out test split,
validation-selected checkpoints score $78.8$ for SAFER vs.\ $73.1$ for SDPO and
$69.4$ for GRPO (Appendix~K), confirming gains are not
validation-selection artifacts.

\paragraph{Allocation, not scale.}
Under the diagnostic protocol (Table~\ref{tab:main-diag}(b); Appendix~E.6),
sweeping $\beta$ across seven values ($64\times$ range) leaves $\beta=1$ optimal
for SDPO at 1.7B and 8B, still trailing SAFER by $2.8$ and $5.9$ points: the
base method is mis-allocated, not mis-scaled. Holding $\beta=1$ fixed, uniform
within-support shuffling of SAFER's coefficients---preserving total mass and the
exact multiset---leaves only $0.3$ of the $2.8$ and $5.9$ points, while
within-response shuffling recovers $46\%$ and $42\%$, showing roughly half the
gain comes from token-level placement. Inverting the token factor drops accuracy
$2.5$ points \emph{below} uniform at 1.7B and $3.5$ below at 8B, ruling out a
variance effect; the unnormalized variant beats its scale-matched control by
$+7.2$ at 1.7B ($68.6$ vs.\ $61.4$) and $+9.8$ at 8B.

\paragraph{Alternative explanations and ablations.}
Five remedies on the identical base method (Appendix~E.7) recover at most $36\%$
of SAFER's gain at 1.7B and 8B: an entropy bonus matched to SAFER's terminal
entropy ($25\%$/$19\%$), a matched length reward ($14\%$/$12\%$), a raised
clip-higher bound (less still), masking out all structural tokens ($36\%$/$32\%$),
and top-$\rho$ masking \citep{wang2025eighty} on teacher entropy ($29\%$/$27\%$).
Both SAFER factors also contribute individually (Table~\ref{tab:main-diag}(b)):
$+1.5$ ($g_i$) and $+1.8$ ($u_{i,t}$) separately vs.\ $+2.8$ together at 1.7B,
and $+2.9$ and $+3.3$ separately vs.\ $+5.9$ together at 8B, confirming neither
substitutes for the other (Appendix~E.8). Design ablations
price certainty-only gating at $-1.3$/$-2.9$ points, hard top-$\rho$ masking on
SAFER's score at $-2.0$, removing the floor ($w_{\min}=0$) at $-1.9$, and
reversing sibling sign at $-2.5$, while all $20$ one-at-a-time sensitivity
settings beat uniform allocation (Appendices~E.9, J).

\paragraph{Mechanism and transfer.}
SAFER reduces saturation on every axis without explicit regularization: at 1.7B
structural share ends at $32.2\%$ vs.\ $70.4\%$, uniformly correct groups at
$44.9\%$ vs.\ $56.4\%$, actor entropy at $7\times$ SDPO, and response length at
$118$ vs.\ $54$ tokens (at 8B: $16\times$ entropy, $132$ vs.\ $48$ tokens).
Appendix~E.10 traces this to interrupting the contraction loop sustained by
collapsed, teacher-supported positions and shows self-scheduling strength
(Figure~\ref{fig:drift}(c)). On SDPO's transfer settings unchanged, SAFER
improves ToolAlpaca \citep{tang2023toolalpaca} by $+6.4$ points (collapse
$198{:}1$) and LiveCodeBench v6 \citep{jain2025livecodebench} by $+3.4$
($41{:}1$), reproducing published baselines within $0.5$ points. Across the
five diagnostic scale/setting points, collapse ratio and gain correlate at
Spearman $\rho=0.90$ (exact one-sided $p=0.042$, $n=5$), a small-sample
ordering check. Out of domain on GSM8K \citep{cobbe2021gsm8k}, MATH-500
\citep{hendrycks2021math,lightman2023letsverify}, GPQA-Diamond
\citep{rein2024gpqa}, and MMLU-Pro \citep{wang2024mmlupro}, SAFER improves
every benchmark, raising the average from $45.7$ to $48.1$ (1.7B) and $60.5$ to
$64.5$ (8B); on 8B MMLU-Pro, SDPO drops $0.4$ below Base while SAFER gains
$+2.4$, mitigating narrowing toward the training distribution (Appendix~E.11).

\section{Conclusion}\label{sec:conclusion}

While credit assignment is central to RL broadly, turning one verifier outcome
into thousands of self-teacher targets creates a distinct supervision allocation
problem that token-mean aggregation answers by default.
That default degrades because dense self-distillation saturates its own
supervision, and saturation is a conjunction: the small region where a collapsed
teacher overrules the policy is among the most informative rather than the
least. SAFER reallocates the dense budget from signals SDPO already computes,
preserves total coefficient mass, and improves peak accuracy, final-checkpoint
retention, and out-of-domain generalization.

Our evaluation covers verifiable-reward tasks at 1.7B--8B scales, and the
continuation probe diagnoses local token-level behavioral impact rather than
per-gradient utility, validated via shuffling and inversion controls. Tracking
actor-to-reference KL and extending SAFER to long-horizon agentic tasks remain
valuable future work (Appendix~M).

\section*{Acknowledgments}
This research is supported by the National Natural Science Foundation of China
(No.62476127,62306140), the Natural Science Foundation of Jiangsu Province
(No.BK20242039), the Fundamental Research Fund for the Central Universities
(NO.NXD2026006), the Disciplinary Basic Research Project Fund (No.ILF26023), the
Research Fund (No.PO250624101698), the Scientific Research Starting Foundation of
Nanjing University of Aeronautics and Astronautics (No.YQR21022), and the High
Performance Computing Platform of Nanjing University of Aeronautics and
Astronautics.

{\small\bibliography{aaai2027}}

\begin{thebibliography}{27}
\providecommand{\natexlab}[1]{#1}

\bibitem[{Agarwal et~al.(2024)Agarwal, Vieillard, Zhou, Stanczyk, Ramos, Geist, and Bachem}]{agarwal2024gkd}
Agarwal, R.; Vieillard, N.; Zhou, Y.; Stanczyk, P.; Ramos, S.; Geist, M.; and Bachem, O. 2024.
\newblock On-Policy Distillation of Language Models: Learning from Self-Generated Mistakes.
\newblock In \emph{International Conference on Learning Representations (ICLR)}.

\bibitem[{Cobbe et~al.(2021)Cobbe, Kosaraju, Bavarian, Chen, Jun, Kaiser, Plappert, Tworek, Hilton, Nakano, Hesse, and Schulman}]{cobbe2021gsm8k}
Cobbe, K.; Kosaraju, V.; Bavarian, M.; Chen, M.; Jun, H.; Kaiser, L.; Plappert, M.; Tworek, J.; Hilton, J.; Nakano, R.; Hesse, C.; and Schulman, J. 2021.
\newblock Training Verifiers to Solve Math Word Problems.
\newblock arXiv:2110.14168.

\bibitem[{Cui et~al.(2025)Cui, Zhang, Chen, Yuan, Wang, Zuo, Li, Fan, Chen, Chen, Ding, Zhou, Liu, and Sun}]{cui2025entropy}
Cui, G.; Zhang, Y.; Chen, J.; Yuan, L.; Wang, Z.; Zuo, Y.; Li, H.; Fan, Y.; Chen, H.; Chen, W.; Ding, N.; Zhou, B.; Liu, Z.; and Sun, M. 2025.
\newblock The Entropy Mechanism of Reinforcement Learning for Reasoning Language Models.
\newblock arXiv:2505.22617.

\bibitem[{Feng et~al.(2024)Feng, Shen, Wang, Zhuang, Tang, Zhang, and Ding}]{feng2024sciknoweval}
Feng, K.; Shen, X.; Wang, W.; Zhuang, X.; Tang, Y.; Zhang, Q.; and Ding, K. 2024.
\newblock SciKnowEval: Evaluating Multi-level Scientific Knowledge of Large Language Models.
\newblock arXiv:2406.09098.

\bibitem[{Gu et~al.(2024)Gu, Dong, Wei, and Huang}]{gu2024minillm}
Gu, Y.; Dong, L.; Wei, F.; and Huang, M. 2024.
\newblock MiniLLM: Knowledge Distillation of Large Language Models.
\newblock In \emph{International Conference on Learning Representations (ICLR)}.

\bibitem[{Hendrycks et~al.(2021)Hendrycks, Burns, Kadavath, Arora, Basart, Tang, Song, and Steinhardt}]{hendrycks2021math}
Hendrycks, D.; Burns, C.; Kadavath, S.; Arora, A.; Basart, S.; Tang, E.; Song, D.; and Steinhardt, J. 2021.
\newblock Measuring Mathematical Problem Solving With the MATH Dataset.
\newblock In \emph{Advances in Neural Information Processing Systems Datasets and Benchmarks Track (NeurIPS)}.

\bibitem[{Hinton, Vinyals, and Dean(2015)}]{hinton2015distilling}
Hinton, G.; Vinyals, O.; and Dean, J. 2015.
\newblock Distilling the Knowledge in a Neural Network.
\newblock arXiv:1503.02531.

\bibitem[{H{\"u}botter et~al.(2026{\natexlab{a}})H{\"u}botter, L{\"u}beck, Behric, Baumann, Bagatella, Marta, Hakimi, Shenfeld, Kleine~Buening, Guestrin, and Krause}]{hubotter2026sdpo}
H{\"u}botter, J.; L{\"u}beck, F.; Behric, L.~D.; Baumann, A.; Bagatella, M.; Marta, D.; Hakimi, I.; Shenfeld, I.; Kleine~Buening, T.; Guestrin, C.; and Krause, A. 2026{\natexlab{a}}.
\newblock Reinforcement Learning via Self-Distillation.
\newblock arXiv:2601.20802.

\bibitem[{H{\"u}botter et~al.(2026{\natexlab{b}})H{\"u}botter, L{\"u}beck, Behric, Baumann, Bagatella, Marta, Hakimi, Shenfeld, Kleine~Buening, Guestrin, and Krause}]{hubotter2026sdpov1}
H{\"u}botter, J.; L{\"u}beck, F.; Behric, L.~D.; Baumann, A.; Bagatella, M.; Marta, D.; Hakimi, I.; Shenfeld, I.; Kleine~Buening, T.; Guestrin, C.; and Krause, A. 2026{\natexlab{b}}.
\newblock Reinforcement Learning via Self-Distillation.
\newblock Version 1, arXiv:2601.20802v1.

\bibitem[{Jain et~al.(2025)Jain, Han, Gu, Li, Yan, Zhang, Wang, Solar-Lezama, Sen, and Stoica}]{jain2025livecodebench}
Jain, N.; Han, K.; Gu, A.; Li, W.-D.; Yan, F.; Zhang, T.; Wang, S.; Solar-Lezama, A.; Sen, K.; and Stoica, I. 2025.
\newblock LiveCodeBench: Holistic and Contamination Free Evaluation of Large Language Models for Code.
\newblock In \emph{International Conference on Learning Representations (ICLR)}.

\bibitem[{Kazemnejad et~al.(2025)Kazemnejad, Aghajohari, Portelance, Sordoni, Reddy, Courville, and Le~Roux}]{kazemnejad2025vineppo}
Kazemnejad, A.; Aghajohari, M.; Portelance, E.; Sordoni, A.; Reddy, S.; Courville, A.; and Le~Roux, N. 2025.
\newblock VinePPO: Refining Credit Assignment in RL Training of LLMs.
\newblock In \emph{International Conference on Machine Learning (ICML)}.

\bibitem[{{Kimi Team}(2025)}]{kimi2025k15}
{Kimi Team}. 2025.
\newblock Kimi k1.5: Scaling Reinforcement Learning with LLMs.
\newblock arXiv:2501.12599.

\bibitem[{Lightman et~al.(2024)Lightman, Kosaraju, Burda, Edwards, Baker, Lee, Leike, Schulman, Sutskever, and Cobbe}]{lightman2023letsverify}
Lightman, H.; Kosaraju, V.; Burda, Y.; Edwards, H.; Baker, B.; Lee, T.; Leike, J.; Schulman, J.; Sutskever, I.; and Cobbe, K. 2024.
\newblock Let's Verify Step by Step.
\newblock In \emph{International Conference on Learning Representations (ICLR)}.

\bibitem[{Liu et~al.(2025)Liu, Chen, Li, Qi, Pang, Du, Lee, and Lin}]{liu2025drgrpo}
Liu, Z.; Chen, C.; Li, W.; Qi, P.; Pang, T.; Du, C.; Lee, W.~S.; and Lin, M. 2025.
\newblock Understanding R1-Zero-Like Training: A Critical Perspective.
\newblock In \emph{Conference on Language Modeling (COLM)}.

\bibitem[{Rein et~al.(2024)Rein, Hou, Stickland, Petty, Pang, Dirani, Michael, and Bowman}]{rein2024gpqa}
Rein, D.; Hou, B.~L.; Stickland, A.~C.; Petty, J.; Pang, R.~Y.; Dirani, J.; Michael, J.; and Bowman, S.~R. 2024.
\newblock GPQA: A Graduate-Level Google-Proof Q\&A Benchmark.
\newblock In \emph{First Conference on Language Modeling (COLM)}.

\bibitem[{Schulman et~al.(2017)Schulman, Wolski, Dhariwal, Radford, and Klimov}]{schulman2017ppo}
Schulman, J.; Wolski, F.; Dhariwal, P.; Radford, A.; and Klimov, O. 2017.
\newblock Proximal Policy Optimization Algorithms.
\newblock arXiv:1707.06347.

\bibitem[{Shao et~al.(2024)Shao, Wang, Zhu, Xu, Song, Bi, Zhang, Zhang, Li, Wu, and Guo}]{shao2024deepseekmath}
Shao, Z.; Wang, P.; Zhu, Q.; Xu, R.; Song, J.; Bi, X.; Zhang, H.; Zhang, M.; Li, Y.~K.; Wu, Y.; and Guo, D. 2024.
\newblock DeepSeekMath: Pushing the Limits of Mathematical Reasoning in Open Language Models.
\newblock arXiv:2402.03300.

\bibitem[{Sheng et~al.(2025)Sheng, Zhang, Ye, Wu, Zhang, Zhang, Peng, Lin, and Wu}]{sheng2025verl}
Sheng, G.; Zhang, C.; Ye, Z.; Wu, X.; Zhang, W.; Zhang, R.; Peng, Y.; Lin, H.; and Wu, C. 2025.
\newblock HybridFlow: A Flexible and Efficient RLHF Framework.
\newblock In \emph{Proceedings of the Twentieth European Conference on Computer Systems (EuroSys)}, 1279--1297. ACM.

\bibitem[{Snell, Klein, and Zhong(2022)}]{snell2022contextdistill}
Snell, C.; Klein, D.; and Zhong, R. 2022.
\newblock Learning by Distilling Context.
\newblock arXiv:2209.15189.

\bibitem[{Tang et~al.(2023)Tang, Deng, Lin, Han, Liang, Cao, and Sun}]{tang2023toolalpaca}
Tang, Q.; Deng, Z.; Lin, H.; Han, X.; Liang, Q.; Cao, B.; and Sun, L. 2023.
\newblock ToolAlpaca: Generalized Tool Learning for Language Models with 3000 Simulated Cases.
\newblock arXiv:2306.05301.

\bibitem[{Wang et~al.(2024{\natexlab{a}})Wang, Li, Shao, Xu, Dai, Li, Chen, Wu, and Sui}]{wang2024mathshepherd}
Wang, P.; Li, L.; Shao, Z.; Xu, R.; Dai, D.; Li, Y.; Chen, D.; Wu, Y.; and Sui, Z. 2024{\natexlab{a}}.
\newblock Math-Shepherd: Verify and Reinforce LLMs Step-by-step without Human Annotations.
\newblock In \emph{Proceedings of the 62nd Annual Meeting of the Association for Computational Linguistics (ACL)}, 9426--9439. Association for Computational Linguistics.

\bibitem[{Wang et~al.(2025)Wang, Yu, Gao, Zheng, Liu, Lu, Dang, Chen, Yang, Zhang, Liu, Yang, Zhao, Yue, Song, Yu, Huang, and Lin}]{wang2025eighty}
Wang, S.; Yu, L.; Gao, C.; Zheng, C.; Liu, S.; Lu, R.; Dang, K.; Chen, X.; Yang, J.; Zhang, Z.; Liu, Y.; Yang, A.; Zhao, A.; Yue, Y.; Song, S.; Yu, B.; Huang, G.; and Lin, J. 2025.
\newblock Beyond the 80/20 Rule: High-Entropy Minority Tokens Drive Effective Reinforcement Learning for LLM Reasoning.
\newblock In \emph{Advances in Neural Information Processing Systems (NeurIPS)}.

\bibitem[{Wang et~al.(2024{\natexlab{b}})Wang, Ma, Zhang, Ni, Chandra, Guo, Ren, Arulraj, He, Jiang et~al.}]{wang2024mmlupro}
Wang, Y.; Ma, X.; Zhang, G.; Ni, Y.; Chandra, A.; Guo, S.; Ren, W.; Arulraj, A.; He, X.; Jiang, Z.; et~al. 2024{\natexlab{b}}.
\newblock MMLU-Pro: A More Robust and Challenging Multi-Task Language Understanding Benchmark.
\newblock In \emph{Advances in Neural Information Processing Systems Datasets and Benchmarks Track (NeurIPS)}.

\bibitem[{Xie et~al.(2026)Xie, Xue, Wu, Li, Wang, Hu, Liu, and Zhang}]{xie2026adakd}
Xie, X.; Xue, Z.; Wu, J.; Li, J.; Wang, Y.; Hu, X.; Liu, Y.; and Zhang, J. 2026.
\newblock {LLM}-Oriented Token-Adaptive Knowledge Distillation.
\newblock In \emph{Proceedings of the AAAI Conference on Artificial Intelligence}, volume~40, 34070--34078.

\bibitem[{Yang et~al.(2025)Yang, Li, Yang, Zhang, Hui, Zheng, Yu, Gao, Huang, Lv et~al.}]{yang2025qwen3}
Yang, A.; Li, A.; Yang, B.; Zhang, B.; Hui, B.; Zheng, B.; Yu, B.; Gao, C.; Huang, C.; Lv, C.; et~al. 2025.
\newblock Qwen3 Technical Report.
\newblock arXiv:2505.09388.

\bibitem[{Yu et~al.(2025)Yu, Zhang, Zhu, Yuan, Zuo, Yue, Dai, Fan, Liu, Liu, Liu, Liu et~al.}]{yu2025dapo}
Yu, Q.; Zhang, Z.; Zhu, R.; Yuan, Y.; Zuo, X.; Yue, Y.; Dai, W.; Fan, T.; Liu, G.; Liu, J.; Liu, L.; Liu, X.; et~al. 2025.
\newblock DAPO: An Open-Source LLM Reinforcement Learning System at Scale.
\newblock In \emph{Advances in Neural Information Processing Systems (NeurIPS)}.

\bibitem[{Zhong et~al.(2024)Zhong, Ding, Shen, Liu, Du, and Tao}]{zhong2024atkd}
Zhong, Q.; Ding, L.; Shen, L.; Liu, J.; Du, B.; and Tao, D. 2024.
\newblock Revisiting Knowledge Distillation for Autoregressive Language Models.
\newblock In \emph{Proceedings of the 62nd Annual Meeting of the Association for Computational Linguistics (Volume 1: Long Papers)}, 10900--10913. Association for Computational Linguistics.

\end{thebibliography}

\appendix

\newpage

\begin{center}
{\LARGE\bfseries Technical Supplement\par}
\vspace{0.5em}
{\large SAFER: Saturation-Aware Supervision Allocation for
Feedback-Conditioned Self-Distillation\par}
\end{center}
\vspace{1em}

\section{Teacher Sharpness as a Global Choice}\label{app:motivation}

The base method's own analysis already isolates teacher sharpness as the
decisive variable, though it acts on it only globally. Comparing feedback
templates, \citet[Table 6, arXiv v1]{hubotter2026sdpov1} report two teachers whose own accuracies
are indistinguishable, $42.4$ and $42.5$, but whose students reach $36.8$ and
$48.9$; the ordering tracks average teacher entropy, $0.07$ versus $0.37$.
Their conclusion is to avoid a template that biases the teacher toward the
student's attempt, because doing so ``reduces the entropy of the student's
distribution, particularly for initially uncertain tokens.'' That is a single
global choice made once before training. We show that the same quantity varies
by more than two orders of magnitude \emph{across positions within one
response} and drifts substantially \emph{across updates within one run}, so no
global template choice can track it.

\section{Extended Related Work}\label{app:related}

\paragraph{Credit assignment in RLVR.}
Policy-gradient post-training with verifiable rewards propagates a single
scalar per trajectory \citep{schulman2017ppo,shao2024deepseekmath}, and much
subsequent work targets the resulting credit-assignment bottleneck: asymmetric
clipping and unbiased normalization stabilize long-horizon updates
\citep{yu2025dapo,liu2025drgrpo}, process reward models supply step-level
scores \citep{lightman2023letsverify,wang2024mathshepherd}, and value-free
estimators recover token-level advantages through additional sampling
\citep{kazemnejad2025vineppo}. These approaches refine or densify a signal that
still originates from a scalar reward. SAFER operates in a setting where the
dense signal is already available from a teacher distribution, and asks how to
distribute it.

\paragraph{On-policy and self-distillation.}
Distillation transfers a teacher's predictive distribution to a student
\citep{hinton2015distilling}; on-policy variants train on the student's own
generations to remove train--test mismatch
\citep{agarwal2024gkd,gu2024minillm}. Self-distillation instead conditions a
single model on privileged context and trains it to match those predictions
without the context \citep{snell2022contextdistill}. SDPO makes the privileged
context the environment feedback for a just-completed rollout, producing a
feedback-conditioned self-teacher and a dense logit-level objective
\citep{hubotter2026sdpo}. SAFER takes this construction as given: it introduces
no teacher, rollout policy, divergence family, or support rule, and modifies
only the aggregation of the dense loss.

\paragraph{Token-level selection and entropy.}
The closest line of work to our token-level factor shows that RLVR gains are
carried by a high-entropy minority of ``forking'' tokens, and that restricting
policy-gradient updates to the top $20\%$ of tokens by \emph{policy} entropy
matches or exceeds full-gradient training \citep{wang2025eighty}. Related
analyses characterize entropy collapse as a central failure mode of RLVR
\citep{cui2025entropy}. SAFER differs on four axes, three of which we
ablate individually; the fourth is definitional, since the policy-gradient branch
is left untouched by construction. It reads the \emph{teacher}, which is the distribution that
actually defines the target rather than the one being updated; it scores a
position by \emph{certainty together with teacher--student agreement} rather
than by entropy alone, which matters because a confident teacher that overturns
the policy is the opposite of a redundant one
(Appendix~\ref{sec:sat-agree}); it acts on the \emph{dense self-distillation
divergence} rather than on an outcome-derived policy gradient; and it
\emph{reallocates softly with preserved total mass} rather than hard-masking a
fixed fraction. Appendix~\ref{sec:design} shows each choice contributes, and that
a top-$\rho$ mask transplanted into the dense branch recovers less than half of
SAFER's gain.

\section{Supervision Saturation in Full}\label{app:saturation}

\begin{figure}[tb]
\centering
\includegraphics[width=\columnwidth]{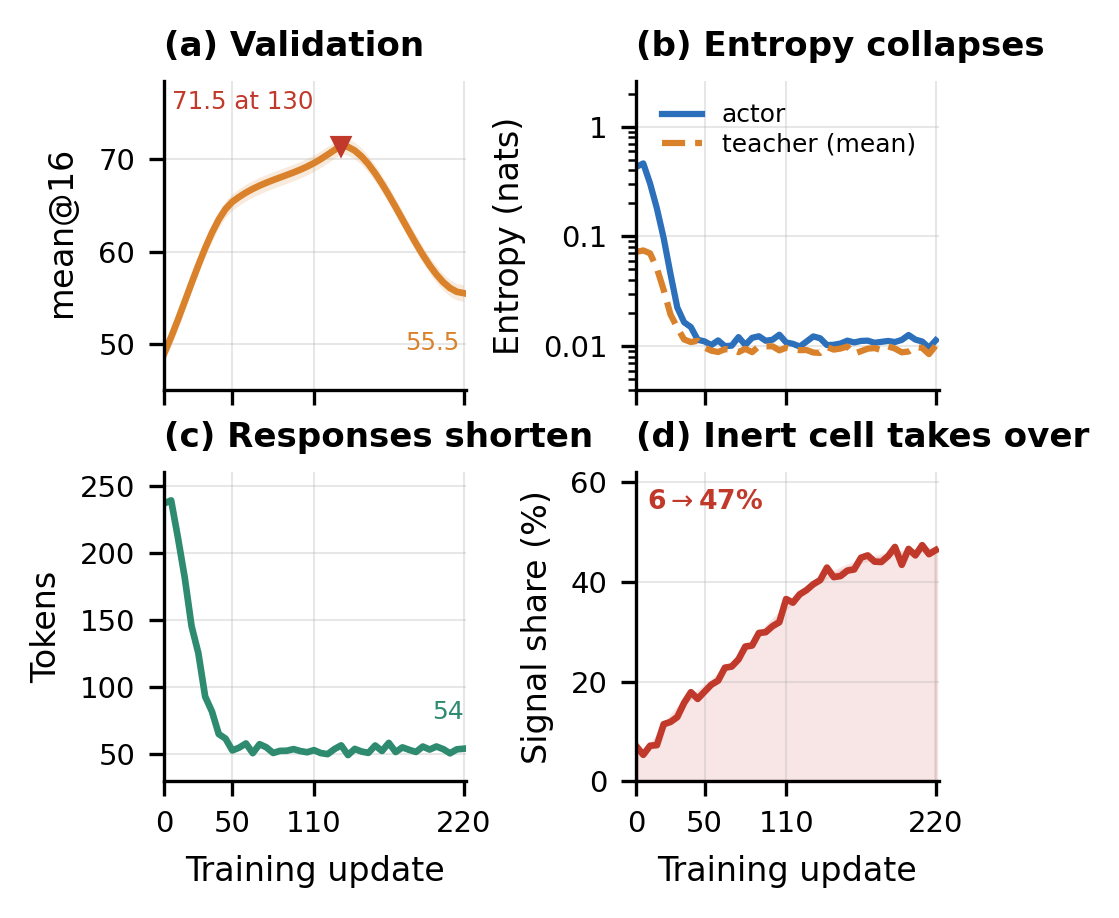}
\caption{Training dynamics of the base method on Materials with Qwen3-1.7B
over approximately five hours of training. Lines connect stored checkpoints for visualization, and shaded
bands are fixed display envelopes rather than confidence intervals
(Appendix~\ref{app:artifact-status}); quantitative statements use the logged
checkpoints. (a) Validation $\mathrm{mean@16}$ peaks at update $150$ and then loses $16$
points. (b) Actor entropy falls $37\times$ and the support-mean teacher entropy
$9\times$, the latter held up by a thin high-entropy tail even as the share of
positions below $0.01$ nats reaches $98.6\%$ (Figure~\ref{fig:drift}a).
(c) Mean response length falls from $235$ to $54$ tokens, $93\%$ of it by update
$40$. (d) The share of dense-signal norm absorbed by the single cell that the
probe of Appendix~\ref{sec:sat-probe} finds inert---already-solved groups at a
collapsed teacher---rises from $6\%$ to $47\%$. Entropy and length contract inside
the first fifty updates, a hundred before validation turns over, which is the ordering saturation
predicts: the supervised population changes first and its consequences
accumulate.}
\label{fig:dynamics}
\end{figure}

We instrument a full five-hour base-method run---Qwen3-1.7B on Materials,
$112{,}640$ responses over the domain's full training pool---and log per-update teacher and
actor statistics, rollout-group composition, and token-level dense-signal norms
at $24{,}246$ sampled supervised positions per logged update. All measurements in this section
use the unmodified token-mean objective of Equation~\eqref{eq:dense}, so they
describe the setting SAFER is designed for rather than its effect. Full
instrumentation details are in Appendix~\ref{app:observer}.

\subsection{The Supervised Support Saturates}\label{sec:sat-support}

Figure~\ref{fig:dynamics} establishes the outer dynamics. Actor entropy contracts
ninefold by update $25$ and $37$-fold by update $50$; mean response length
completes $93\%$ of its fall from $235$ to $54$ tokens by update $40$; and
validation peaks at update $150$ before losing $16$ points. The ordering matters:
the distributional contraction is essentially finished a hundred updates before
validation degrades, which is consistent with a mechanism
that first changes what is supervised and only later changes what is learned. It
also shows why a peak-within-budget number can remain strong even when later
checkpoints deteriorate.

Figure~\ref{fig:drift} measures saturation directly at both granularities, and
the changes are substantial. At the token level, the uncertain minority---%
positions where the teacher retains at least $0.01$ nats of entropy and
therefore still spreads mass over alternatives---contracts from
$20\%$ of the supervised support to $1.4\%$, a $14$-fold reduction, so that
$98.6\%$ of supervised positions end the run facing a teacher that is
effectively a point mass. Appendix~\ref{sec:sat-agree} separates that collapsed
majority into the part that merely restates the policy and the part that
overrules it, which is the distinction the method turns on; the drift measured
here is of collapse itself. Content positions fall from $84\%$ to $30\%$ over the
same interval, which identifies what replaces them: because the number of
end-of-sequence, punctuation, and answer-format tokens per response is fixed by
the task template while response length collapses from $235$ to $54$ tokens,
formatting scaffolding is arithmetically forced to dominate the support.
Response-level saturation follows the same trajectory. Outcome-varying rollout
groups---those in which the dense branch can contrast a successful sibling
against a failed one---fall from $61\%$ to $29\%$ of all groups, uniformly
wrong groups from $22\%$ to $15\%$, and uniformly correct groups rise from
$17\%$ to $56\%$.

Both trends can arise as ordinary consequences of optimization rather than as
an isolated failure mode. A method that sharpens the policy will reduce
teacher entropy, because the teacher is the sharpened policy under additional
context; a method that improves accuracy will produce more uniformly correct
groups. Under Equation~\eqref{eq:dense} the coefficient budget follows this
drift mechanically, since each position's share depends only on the size of the
support.

\subsection{The Uniform Budget Follows the Drift}\label{sec:sat-budget}

A potential concern is that the saturated
positions may be harmless: where the teacher has collapsed onto the token the
student already chose, $D_{i,t}$ is itself near zero, so the update may already
ignore them without any reweighting. We test this by measuring, for every cell
of the joint partition by rollout state and teacher entropy, both that cell's
share of supervised positions and its share of logged dense-signal norm
(Figure~\ref{fig:enrichment}). We call the ratio of the two the cell's
\emph{enrichment}: it is above one where a position carries more gradient than
its share of the support would suggest. Both quantities are logged directly. Their
share-weighted mean is one by construction, since enrichment is a ratio of two
shares over the same partition; we say so because it fixes the scale of the
numbers below---an enrichment of $5$ means five times the average position, not
five times some absolute quantity---and not because the identity tests anything.

The reply does not survive the arithmetic. Enrichment in the saturated bin is
$0.90$, so those positions are mildly \emph{under}-represented per token---but
because they hold $97.3\%$ of the support they still absorb
$0.973\times0.90=87.6\%$ of all realized dense-signal norm. The three bins
between $0.05$ and $2$ nats, which the probe of Appendix~\ref{sec:sat-probe} will
show to be worth $3.4$ to $7.2$ points, are enriched by $4.8$ to $6.8\times$ per
token, yet they hold $1.5\%$ of the support and receive $7.9\%$ of the signal
norm. Saturated supervision is
not a set of vanishing terms that the optimizer quietly discards; it is the
dominant term in both the explicit coefficient budget and the realized gradient,
by sixty-five to one in the first and eleven to one in the second.

Enrichment also varies along the response axis in a way the entropy axis cannot
express. Among the four rollout states, responses from already-solved groups are
the least enriched per token ($4.5\times$ averaged over the intermediate-entropy
columns) and under-performing siblings of outcome-varying groups the most
($6.0\times$), while Figure~\ref{fig:response-states} shows that the least
enriched state is precisely the one whose share of dense signal grows to
dominate. Response state separates trajectories, teacher entropy separates
positions within them, and neither is recoverable from the other, which is why
SAFER uses both rather than a single composite score.

\subsection{Saturated Supervision Does Not Change Outcomes}\label{sec:sat-probe}

\begin{figure}[tb]
\centering
\includegraphics[width=\columnwidth]{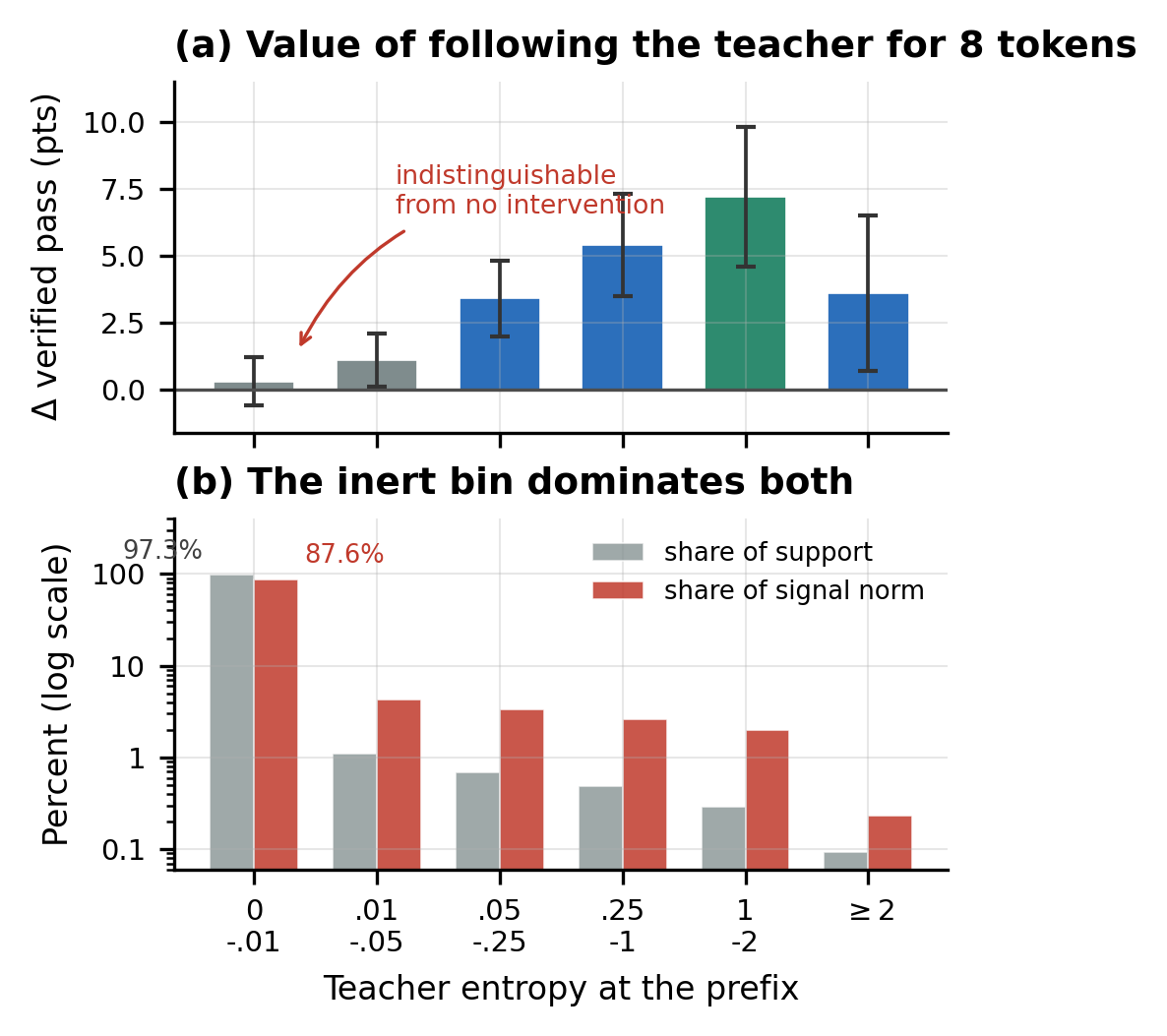}
\caption{Forced-continuation probe on Materials, $12{,}637$ supervised prefixes.
(a) Effect on the verified pass rate of replacing the next eight tokens with the
teacher's own choices, relative to letting the policy continue from the identical
prefix, stratified by teacher entropy. Error bars are 95\% bootstrap intervals
over prompt clusters. Only the saturated bin is consistent with no effect; the
effect peaks at $+7.2$ points and falls back once the teacher becomes too diffuse
to commit. (b) The same bins by share of the supervised support and share of
realized dense-signal norm, on a logarithmic axis. The one bin with no measurable
effect holds $97.3\%$ of the support and $87.6\%$ of the signal norm, while every
bin with a measurable effect is enriched per token yet marginal in total.}
\label{fig:probe}
\end{figure}

The measurements so far describe where the dense budget goes. They do not by
themselves show that the budget is misplaced, because a position could be
low-entropy and still be worth imitating. We test this directly with an
interventional probe. At a sampled supervised prefix $y_{i,<t}$ we force the
next $k=8$ tokens to the teacher's own greedy choices under
$\pi_T(\cdot\mid x, y_{i,<t}, f_i)$, allow the policy to complete the response,
and score the completion with the task verifier. The control resumes the policy
from the identical prefix without intervention. The difference in verified pass
rate isolates the value of following the teacher at that position, holding the
prefix fixed. Appendix~\ref{app:probe} gives the full protocol together with
robustness checks over $k$, over content-only positions, and over sampled
rather than greedy teacher tokens.

\paragraph{What the probe licenses.}
The probe measures the local continuation value of a supervised position, while
Appendix~\ref{sec:sat-budget} measures the share of realized gradient that
position already receives. Neither quantity alone identifies a misallocation:
a position could be inert but cost nothing, or expensive but valuable. Read
together they do, because they are the two factors of the same product. A bin that
consumes $87.6\%$ of the realized dense-signal norm while a controlled
intervention on it moves the verified outcome by $0.3$ points is expensive and
nearly inert at once, and the objective has no mechanism to notice.
Appendix~\ref{sec:sat-agree} shows that even that $0.3$ is concentrated in a small
and identifiable part of the bin.

\paragraph{Result.}
Figure~\ref{fig:probe}(a) reports the entropy-stratified effect, with per-bin
counts and intervals in Table~\ref{tab:probe}. The effect rises with teacher
entropy over most of the range and vanishes at the bottom of it: forcing the teacher's choices
changes the verified pass rate by $+0.3$ points (95\% CI $[-0.6,+1.2]$) when
teacher entropy is below $0.01$, rising to $+7.2$ points ($[+4.6,+9.8]$) in the
$[1,2)$ range before declining to $+3.6$ points above $2$, where the teacher no
longer commits to a particular continuation.

\paragraph{What the null does and does not mean.}
Two caveats qualify this result. First, the interval is wide relative to the
larger effects reported in the other bins:
$+0.3$ with an upper bound of $+1.2$ does not establish that the effect is
exactly zero. What the comparison needs is weaker and is unaffected---value per
unit of budget. Even at the upper bound, the collapsed bin returns
$1.2$ points while consuming $87.6\%$ of the realized signal norm, against
$3.4$ to $7.2$ points from bins consuming $7.9\%$: even this conservative
comparison puts their value-per-budget ratios roughly $30$--$70\times$ apart.
Second, in the part of the collapsed bin
where the teacher agrees with the policy the intervention is close to a no-op by
construction, because the tokens it forces are the ones the policy was already
going to emit. This is part of the measured phenomenon rather than a nuisance
confound: supervision there asks the policy to do what it already does. It is also
why the split of Appendix~\ref{sec:sat-agree} matters, since the remaining $3.2\%$
of the support is where the same intervention is not a no-op and does move the
outcome.

Table~\ref{tab:probe2d} stratifies the same prefixes jointly by rollout state,
which is what separates the two granularities empirically rather than by
analogy. Both axes carry signal and they compound. The effect increases from
uniformly correct groups through outcome-varying groups to uniformly wrong groups
in every entropy band, and the spread along the response axis widens with
entropy, from a range of $0.7$ points in the collapsed band to $11.5$ in the
diffuse band. In the collapsed band that $0.7$-point spread is smaller than the
individual half-widths, so the ordering there is a trend rather than a resolved
one; it is resolved in the two bands where the intervention has an effect at all. The
response factor is broadcast over the collapsed band as well, but those positions
carry both the smallest divergence and the strongest token-level attenuation, so
its influence concentrates where the ordering is resolved. The extremes are the two cells
that matter: the same eight-token intervention is worth $+0.1$ points where the
group is already solved and the teacher has collapsed, and $+13.9$ points where
the group is unsolved and the teacher still resolves a decision.

Combining this with Appendix~\ref{sec:sat-budget} gives the quantitative core of
the paper. The bin with no measurable effect holds $97.3\%$ of the supervised
support and absorbs $87.6\%$ of the realized dense-signal norm, while the three bins
between $0.05$ and $2$ nats hold $1.5\%$ of the support and receive $7.9\%$ of
the signal norm. Equation~\eqref{eq:dense} has no term that can
express this asymmetry: it assigns both an identical share $1/M$. This is a
misallocation of a fixed budget, not an absence of useful signal.

\begin{table}[tb]
\centering
\small
\setlength{\tabcolsep}{4pt}
\begin{tabular}{lccc}
\toprule
Rollout state & $h<0.01$ & $0.01\!\le\!h\!<\!0.25$ & $h\ge0.25$ \\
\midrule
uniformly correct   & $+0.1$ & $+0.8$ & $+2.4$ \\
outcome-varying, $a_i>0$   & $+0.3$ & $+1.8$ & $+5.5$ \\
outcome-varying, $a_i<0$   & $+0.6$ & $+3.7$ & $+11.0$ \\
uniformly wrong   & $+0.8$ & $+4.7$ & $\mathbf{+13.9}$ \\
\midrule
share of support    & 97.3\% & 1.8\% & 0.9\% \\
\bottomrule
\end{tabular}
\caption{Forced-continuation effect on the verified pass rate (points),
stratified jointly by rollout state and teacher entropy over the same
$12{,}637$ prefixes. The effect increases down every column and
across every row, and the two axes compound: the response-state spread widens
from $0.7$ points in the collapsed band, where it is inside the intervals, to
$11.5$ points in the diffuse band, where it is not.
Half-widths of the 95\% intervals range from $0.8$ points in the top-left
cell to $3.6$ in the bottom-right; the full table with intervals and cell counts
is in Appendix~\ref{app:probe}.}
\label{tab:probe2d}
\end{table}

\subsection{Certainty, Agreement, and Value}\label{sec:sat-agree}

Three quantities have been in play and they are not the same. \emph{Teacher
certainty} is a property of one distribution, measured by $h_{i,t}$.
\emph{Teacher--student agreement} is a relation between two, measured by the
teacher's probability of the token the policy actually emitted.
\emph{Supervision value} is a causal quantity, and we have two partial handles
on it: the probe measures how much following the teacher changes the verified
outcome, and enrichment measures how much realized gradient the position already
consumes. Nothing forces the three to coincide, and the distinction is not
academic: a teacher that has collapsed onto a token the policy did \emph{not}
emit is a correction, which is the entire purpose of conditioning on feedback.
Low entropy at such a position signals a maximally decisive target rather than a
redundant one.

Table~\ref{tab:inform} measures the split. Of the collapsed mass, $96.7\%$ is
the teacher restating the token the student already chose. That branch is
$94.1\%$ of the whole supervised support, is \emph{under}-represented per token
at $0.72$, still absorbs $67.5\%$ of all realized dense-signal norm, and the
probe moves the verified outcome by $+0.1$ points on it. The remaining $3.3\%$ of
the collapsed mass is the teacher overruling the student. That branch is
$3.2\%$ of the support, is enriched $6.20\times$ per token, absorbs $20.1\%$ of
the realized signal norm, and the probe moves the verified outcome by $+6.1$
points on it, obtained at the \emph{lowest} entropies in the run. Only the two
cells in the bottom-right corner of Table~\ref{tab:probe2d} have a larger point
estimate, though its interval overlaps several of the others.

Two conclusions follow, and the second is a constraint on the method rather than
an observation. First, the saturated population is the conjunction of the two
properties and not either one: it is $94.1\%$ of the support, not the $97.3\%$
that certainty alone selects. Second, any gate that reads certainty alone
attenuates the overruling branch exactly as hard as the restating branch, and so
spends its strongest intervention on the most valuable region it can reach.
Section~\ref{sec:token} therefore multiplies the two terms, and
Appendix~\ref{sec:design} reports what the certainty-only form costs.

We also record what this evidence does not establish. The probe intervenes on
tokens rather than on the loss and enrichment describes realized magnitude
rather than usefulness, so together they license the claim the paper makes---an
expensive share of the budget sits where a controlled intervention does not move
the outcome---but not the stronger claim that gradient value is a known function
of $h_{i,t}$ and $\alpha_{i,t}$. SAFER's factors are accordingly bounded and
strictly positive rather than estimates of that function.

\subsection{Verifier Validity Does Not Determine the Teacher}\label{sec:sat-jsd}

A natural objection is that a verified teacher target is correct by
construction and therefore uniformly worth imitating. We test the premise by
constructing alternative verifier-valid sibling teachers for the same prompt
and measuring their pairwise Jensen--Shannon divergence. Among teachers that
all pass the verifier, divergence is substantially larger at high-entropy than
at low-entropy positions ($+0.135$ JSD, 95\% CI $[0.078,0.184]$, $96$ prompt
clusters; Appendix~\ref{app:diagnostics}). Verifier validity thus fixes the
outcome, not the local distribution: at exactly the positions the probe
identifies as consequential, equally valid teachers disagree about what to do.
A uniform coefficient treats this disagreement and the near-deterministic
agreement at structural positions as equally authoritative.

\subsection{Summary}\label{sec:sat-summary}

Four findings drive the method. Teacher collapse grows monotonically at the
token level and rollout-group saturation at the response level, and both grow
because optimization succeeds (Appendix~\ref{sec:sat-support}). The token-mean
objective tracks that drift, spending $97.3\%$ of its coefficient budget and
$87.6\%$ of its realized gradient over the run on collapsed positions, and
$98.6\%$ of the budget on them by the last update
(Appendix~\ref{sec:sat-budget}). A controlled intervention shows those positions
do not change verified outcomes on average, while the $2.7\%$ where the teacher
stays diffuse change them by up to $13.9$ points, with rollout state and teacher
entropy contributing separately and multiplicatively
(Appendix~\ref{sec:sat-probe}). And collapse is inert only where the teacher also
agrees with the student: the $3.2\%$ of the support where a collapsed teacher
overrules the student is worth $+6.1$ points
(Appendix~\ref{sec:sat-agree}). Three consequences follow for the design. The
remedy is a reallocation of the existing budget rather than a new teacher or a
new support rule; it must read both granularities, because the probe shows
neither dominates the other; and its token-level term must read certainty and
agreement together rather than entropy alone.

\section{SAFER: Design Details}\label{app:method}

\subsection{Design Requirements}\label{sec:desiderata}

Figure~\ref{fig:overview} places SAFER inside one update: the teacher, the
divergence, and the support mask are all constructed first, and SAFER acts only
on the aggregation that follows. The diagnostics constrain that intervention in
three ways.

\textbf{(D1) Scale preservation.}
An allocation claim must be separable from a strength claim. Any reweighting
that changes the total coefficient mass also changes the effective dense
coefficient, so its effect is confounded with $\beta$. SAFER therefore
normalizes its coefficients to unit mean on the supervised support, making the
total identical to Equation~\eqref{eq:dense} by construction.

\textbf{(D2) Softness and positivity.}
Saturation is a matter of degree and its measurement is noisy: teacher entropy
is low both at structural positions and at genuine knowledge the policy has
consolidated. Hard masking discards the second case irrecoverably. SAFER's
factors are continuous and strictly positive, so every base-supervised position
retains supervision and no support decision is altered. We are precise about what
this buys, because at the reported width the certainty term is close to an
indicator: what softness contributes is a positive floor rather than a gradual
ramp in entropy, together with a genuinely continuous agreement term.
Appendix~\ref{sec:design} quantifies both, at $1.9$ points for the floor and $2.0$
for not thresholding.

\textbf{(D3) No additional machinery.}
Every input is already computed by the base method. Rollout evidence is the
advantage the policy-gradient branch already forms; teacher entropy is a
reduction over the teacher logits already materialized to build the target; and
the teacher's probability of the emitted token is one gather from that same
distribution. SAFER adds no forward pass, no rollout, and no parameters.

Three implementation points follow from (D1)--(D3) and matter enough to state
here. First, $w_{i,t}$ is treated as a constant: the coefficients are detached
before multiplying the divergence, because a differentiable coefficient would let
the objective reduce its loss by lowering $q_{i,t}$ instead of lowering
$D_{i,t}$. Making them differentiable costs $3.2$ points and destabilizes
training (Appendix~\ref{app:robust}). Second, the base method distills only the
top-$K$ teacher logits with a tail term, and we read both token-level quantities
from that same distribution \emph{including} the tail: dropping the tail biases
the entropy downward precisely at the diffuse positions the gate is meant to
protect and costs $1.0$ point, and the emitted token falls outside the top-$K$
often enough that its probability has to be taken from the tail rather than
treated as zero. Third, mean normalization couples the coefficient of one
position to the rest of the batch through $\bar q$. The coupling is weak in
practice---halving or doubling the batch moves the result by at most $0.6$
points, and an exponential moving average of $\bar q$ across updates is
equivalent---but it is a property of the estimator rather than of the method, so
we report it.

\subsection{Token Factor: Further Properties}\label{app:token-extra}

At the reported $\tau_H=0.05$ and $s_H=0.01$ the certainty term moves from
$0.95$ to $0.05$ over $h\in[0.02,0.08]$, so it is closer to an indicator on the
collapsed region than to a ramp; the continuous quantity that matters at these
settings is $\alpha_{i,t}$. Appendix~\ref{app:sensitivity} sweeps $s_H$ over a
$20\times$ range: a tenfold wider transition costs $1.1$ points, so the
sharpness is not what carries the result, and no setting of it falls back to
uniform allocation.

Two further properties are worth noting. The gate is one-sided in certainty: it
attenuates collapsed positions but does not attenuate diffuse ones. This follows
the probe, whose decline above $h=2$ is visible but whose interval overlaps the
peak bin, and which in any case concerns $0.09\%$ of the supervised support; a
two-sided variant changes the science average by $0.1$ points
(Appendix~\ref{sec:design}). It is also why the two terms enter as a
product rather than separately, since $\alpha_{i,t}$ is small at a diffuse
teacher for a reason that has nothing to do with disagreement, and multiplying by
$c_{i,t}$ discounts exactly that case. And both terms read the teacher rather than
the student. The teacher is the distribution that defines the target, so its
entropy measures how much the target constrains the next token and its
probability of the emitted token measures whether the target differs from what
the policy already does; the student's own entropy measures neither.
Appendix~\ref{sec:design} shows the teacher-side choice is worth $1.5$ points.

Because $94.1\%$ of the support is both collapsed and in agreement, the token
factor still drives the bulk of the reallocation, and it does so with a definite
dynamic range rather than a marginal tilt: its own span is $3.6$-fold, bounded by
$1/(1-\lambda)=4$, and together with the response factor it puts $\hat q_{i,t}$
between $0.57$ and $6.10$, a $10.7$-fold ratio. This is the same
qualitative conclusion that \citet{wang2025eighty} reach for outcome-derived
policy gradients, where a high-entropy fifth of tokens carries the gains,
sharpened by roughly an order of magnitude because a feedback-conditioned
self-teacher is far more concentrated than the policy it is built from.

\subsection{Proof of Proposition~\ref{prop:budget}}\label{app:proof}

\begin{proof}
Since $M\ge1$ and $q>0$ on the support, $\bar q=M^{-1}\sum_{i,t}m_{i,t}q_{i,t}$
is well defined and strictly positive, so
$\sum_{i,t}w_{i,t}=\bar q^{-1}\sum_{i,t}m_{i,t}q_{i,t}
=M\left(\sum_{i,t}m_{i,t}q_{i,t}\right)/\left(\sum_{i,t}m_{i,t}q_{i,t}\right)=M$.
Both objectives divide by the same $M$, so both are convex combinations of
$\{D_{i,t}\}$ over $\{m_{i,t}=1\}$ with weights summing to one, which gives the
common bound; and a convex combination of identical values equals that value.
Because $u_{i,t}>1-\lambda>0$ and $g_i\ge w_{\min}>0$, the hypothesis on $q$
holds for SAFER at every setting reported in this paper.
\end{proof}

\subsection{Numerical Guard and the Scope of Budget Preservation}\label{app:eps}

\begin{remark}[Numerical guard]
\label{rem:eps}
The implementation writes each masked mean as
$\left(\sum m\,\cdot\right)/\left(\sum m+\epsilon\right)$ with
$\epsilon=10^{-6}$, so that it returns $0$ on an empty support. Because the same
$\epsilon$ enters $\bar q$ and $\mathcal{L}_{\mathrm{SAFER}}$ it cancels between
them exactly, and the computed loss is
$\left(\sum_{i,t}m_{i,t}q_{i,t}D_{i,t}\right)/\left(\sum_{i,t}m_{i,t}q_{i,t}\right)$
for every $\epsilon\ge0$. The coefficients it implies sum to $M+\epsilon$ instead
of $M$, so Proposition~\ref{prop:budget} holds for the code up to a relative
error of $\epsilon/M\le10^{-6}$, and holds exactly for the objective whose
gradient is taken.
\end{remark}

Proposition~\ref{prop:budget} is what makes the paper's claim identifiable, and
it is worth being exact about how far it goes. It says SAFER is not a rescaling
of the dense branch: the coefficient sum is fixed, so no choice of $\beta$
produces SAFER's objective. It does \emph{not} say the realized gradient
magnitude is unchanged, because the coefficients are correlated with
per-position signal norm by design---moving budget toward positions that carry
more gradient is the point. We therefore measure the residual rather than leave
it to be assumed: on the late-training support the coefficient-weighted signal
norm is $1.15\times$ its value under uniform allocation, a factor that lies well
inside the $64\times$ sweep of Appendix~\ref{sec:scale} whose optimum is the
default $\beta$. A magnitude effect of that size cannot account for a $5.9$-point
margin when a $2\times$ change in $\beta$ costs $3.9$ points. Beyond scale, SAFER
departs from the base objective only to the extent that $D_{i,t}$ varies across
the supervised support, which is precisely the variation the diagnostics
established. The
normalization is not cosmetic at these settings: the unnormalized field has
$\bar q=0.098$ on the late-training support, so omitting the division would
silently reduce the effective dense coefficient tenfold and confound the
comparison beyond repair.
Figure~\ref{fig:gates} in Appendix~\ref{app:diagnostics} plots both factors and
their product at the settings used throughout the paper.

\begin{remark}[What the proposition does not fix]
\label{rem:shape}
Preserving the total does not pin down the assignment. Two objectives can share
both the total coefficient mass and the multiset of coefficients while
distributing them over different positions. Appendix~\ref{sec:scale} therefore
reports a control that randomly permutes $\hat q$ within the supervised
support, holding the total and the multiset fixed and varying only the
assignment.
\end{remark}

\subsection{Algorithm and Cost}\label{sec:algo}

\begin{algorithm}[t]
\caption{SAFER within one base-method update}
\label{alg:safer}
\textbf{Input}: rollout group $\{y_i\}_{i=1}^{G}$, feedback $\{f_i\}$, teacher
logits, advantages $A_{i,t}$, mask $m_{i,t}$\\
\textbf{Output}: reallocated dense loss
\begin{algorithmic}[1]
\STATE Compute $D_{i,t}$ and $m_{i,t}$ as in the base method.
\FOR{each response $y_i$}
\STATE $a_i \leftarrow$ masked mean advantage (Eq.~\ref{eq:evidence}).
\ENDFOR
\STATE Compute group pass rates $p_j$ and factors $g_i$
(Eq.~\ref{eq:evidence}).
\FOR{each supervised position $(i,t)$}
\STATE $h_{i,t}\leftarrow$ entropy of teacher logits (Eq.~\ref{eq:uit}).
\STATE $\alpha_{i,t}\leftarrow$ teacher probability of the emitted token
$y_{i,t}$.
\STATE $u_{i,t}\leftarrow
1-\lambda\,\sigma((\tau_H-h_{i,t})/s_H)\,\alpha_{i,t}$.
\STATE $q_{i,t}\leftarrow g_i u_{i,t}$.
\ENDFOR
\STATE $\bar q \leftarrow$ masked mean of $q$; \;
$w_{i,t}\leftarrow m_{i,t}q_{i,t}/\bar q$.
\STATE \textbf{return} $\sum_{i,t}w_{i,t}D_{i,t}\,/\,\sum_{i,t}m_{i,t}$.
\end{algorithmic}
\end{algorithm}

Algorithm~\ref{alg:safer} makes the intervention boundary explicit: the
teacher, divergence, support mask, and policy-gradient branch are all
constructed before any SAFER quantity is evaluated. In our implementation the
entire method is a replacement of one aggregation call, and the added cost is
one entropy reduction and one gather over teacher logits that are already in
memory plus two group-level reductions. Measured over the full diagnostic run this is
$+0.7\%$ wall-clock step time and no measurable change in peak memory
(Appendix~\ref{app:impl}).

\section{Extended Experimental Results}\label{app:exp}

\subsection{Setup in Full}\label{app:setup}

\paragraph{Tasks and metric.}
We train and evaluate on the four undergraduate-level science reasoning subsets
of SciKnowEval---Chemistry, Physics, Biology, and Materials
science \citep{feng2024sciknoweval}---using the same multiple-choice prompt
template, verifier, and train/validation split for every method. The primary
metric is $\mathrm{mean@16}$: validation accuracy averaged over $16$ sampled
responses per question at temperature $0.7$ and top-$p$ $0.95$. We evaluate at
regular checkpoints (nominally every five optimizer updates) and select the best
checkpoint whose elapsed training time does not exceed the relevant budget.
Thus, the checkpoint grid is update-indexed but the experimental budget is not.
For Qwen3-1.7B, E/M/L are $1$, $2.5$, and $5$ hours; for Qwen3-4B and
Qwen3-8B, they are $1$, $5$, and $10$ hours, exactly as in
Table~\ref{tab:main}. These budgets provide a common exposure axis within each
model size and are not intended to compare throughput across model sizes. All
methods at a given size run on the same hardware and under the same wall-clock
limits. Because throughput and generated response length can vary slightly by
method, neither optimizer-update count nor realized token count is constrained
to be identical. Appendix~\ref{sec:stability} clarifies peak and boundary
checkpoints. A separately labelled supplementary protocol also reports a
disjoint-test check in Appendix~\ref{app:robust}; it is not used to select any
primary checkpoint.

\paragraph{Methods.}
All runs start from Qwen3-1.7B, Qwen3-4B or Qwen3-8B base checkpoints
\citep{yang2025qwen3}. The primary table compares the frozen base checkpoint with GRPO using
asymmetric clipping and unbiased length normalization
\citep{shao2024deepseekmath,yu2025dapo,liu2025drgrpo}; SDPO, the
feedback-conditioned dense self-distillation baseline
\citep{hubotter2026sdpo}; and SAFER. All dense methods share the
identical teacher construction, divergence, support mask, and dense coefficient
$\beta$; they differ only in the aggregation of Equation~\eqref{eq:dense}.

\paragraph{Implementation.}
All runs use $8\times$ NVIDIA H100 80\,GB on a single node with verl
\citep{sheng2025verl}, PyTorch 2.6, and vLLM 0.8.5. We sample $G=8$ rollouts for
each of $64$ prompts per update and take one gradient step per generation batch,
so all methods are strictly on-policy. The optimizer is AdamW at learning rate
$1\times10^{-6}$ with gradient clipping at $1.0$. The dense branch uses reverse
KL over top-$64$ teacher logits with a tail term, and $\beta=1.0$. SAFER uses
$T_a=1.0$, $w_{\min}=0.2$, $\tau_H=0.05$, $s_H=0.01$, and $\lambda=0.75$ for
every task and model size. Its five constants were chosen once on Qwen3-1.7B
Materials and never re-tuned; every baseline receives the same hyperparameter
search that SAFER received, described in Appendix~\ref{app:robust}. Every
configuration is run with three seeds and we report the mean. Complete settings
are in Appendix~\ref{app:impl}. Appendix~\ref{app:seeds} gives per-seed values
for the separately labelled supplementary protocol, while Appendix~\ref{app:robust}
uses that same protocol to test the divergence family, top-$K$
truncation, and batch size. Neither section changes the stopping rule of the
primary comparison.

\subsection{Main Results in Detail}\label{app:main-full}

Table~\ref{tab:main} reports the main comparison. SAFER improves the science
average over SDPO at all three budgets and all three model sizes. The late-budget
margins are $+5.6$, $+2.6$, and $+1.8$ points at 1.7B, 4B, and 8B,
respectively: SAFER reaches $72.2$ against $66.6$, $74.1$ against $71.5$,
and $75.1$ against $73.3$. These are the time-budgeted L entries reported in
Table~\ref{tab:main}.

The comparison against outcome-only GRPO reproduces and then extends what
\citet{hubotter2026sdpo} report. At 1.7B SDPO remains close to GRPO while SAFER
leads in science average ($66.6$ and $72.2$ against $65.4$). The domain-level
comparison remains heterogeneous; Table~\ref{tab:main} gives the complete
time-budgeted results.

Two regularities in the table are worth naming because they are easy to misread.
First, SDPO realizes most of its eventual peak by the M budget---$94\%$ of its
gain over the base checkpoint, against $86\%$ for SAFER at 1.7B. This does not by
itself establish convergence; the separately labelled supplementary trajectory in
Appendix~\ref{sec:stability} shows why peak and final-checkpoint behavior should
not be conflated, without changing the primary stopping rule. Second, E is a
one-hour boundary at every scale but M and L are model-size-specific time
budgets, so each trajectory should be interpreted within its own model size.
This observation concerns the time-budgeted checkpoints; it is separate from
the supplementary seed analysis below.

\paragraph{Additional supplementary analyses.}
Several analyses below use separately stored diagnostic checkpoints and
summarize validation with a trailing five-evaluation mean. Their purpose is to
isolate mechanisms, components, and implementation choices, rather than to
redefine the experimental budget. Since their checkpoint set and summary
statistic differ from the time-budgeted peak protocol of
Table~\ref{tab:main}, their absolute scores should not be read as alternative values
for the primary E/M/L entries.

\subsection{Saturation Deepens with Scale}\label{sec:scaling}

\begin{table}[tb]
\centering
\small
\setlength{\tabcolsep}{4pt}
\begin{tabular}{lccc}
\toprule
& 1.7B & 4B & 8B \\
\midrule
Collapsed positions per uncertain one & 82:1 & 124:1 & 166:1 \\
Inert share of the support (\%) & 95.5 & 96.4 & 97.0 \\
Uniformly correct groups (\%) & 54 & 62 & 69 \\
Unnormalized mean coefficient $\bar q$ & 0.100 & 0.093 & 0.086 \\
\midrule
SDPO peak science average & 66.6 & 71.5 & 73.3 \\
SAFER peak science average & \textbf{72.2} & \textbf{74.1} & \textbf{75.1} \\
Gain at the late time budget & $+5.6$ & $+2.6$ & $+1.8$ \\
\bottomrule
\end{tabular}
\caption{Cross-scale diagnostic and outcome summary. The upper block is measured
on separately stored supplementary diagnostic checkpoints; the accuracy block reproduces the primary
time-budgeted L peaks from Table~\ref{tab:main}. The blocks have different
stopping rules and are juxtaposed descriptively, not as a matched-exposure causal
comparison. In the diagnostic block, a larger model solves more rollout groups and builds a sharper teacher,
so the collapsed share of the support rises from $98.8\%$ to $99.4\%$ and the
ratio of collapsed to uncertain positions with it, by a factor of $2.0$. Both are
averaged over the four domains, so this table and Table~\ref{tab:persat} share a
base. That
ratio reads certainty alone, so we also give the inert share---collapsed
\emph{and} agreeing, the conjunction of Appendix~\ref{sec:sat-agree}---which rises
alongside it because a stronger model's teacher more often confirms the policy than
overrules it. The peak gain remains positive but decreases with model size, so
the saturation level is a mechanism diagnostic rather than a stand-alone
predictor of effect size. The
unnormalized mean coefficient $\bar q$ falls, so the attenuation that
Proposition~\ref{prop:budget} removes would grow from $10.0\times$ to
$11.6\times$. Every row is a four-domain average; the Materials trace of
Section~\ref{sec:saturation} is more saturated than that average on the group rows
and slightly less on the entropy rows, which is why its $\bar q$ is $0.098$.}
\label{tab:scaling}
\end{table}

Table~\ref{tab:scaling} deliberately separates the supplementary diagnostic block
from the primary time-budgeted outcome block. The former shows that saturation
is not a fixed property of the setting: it deepens with model capacity, for the same reason it
deepens over training. A stronger model solves more rollout groups, so uniformly
correct groups rise from $54\%$ to $69\%$ of all groups---note that the same
metric means different things in the two directions, since across scales it rises
together with validation accuracy while within a run under the base method it
rises as validation falls, and it is that joint movement rather than the level
that identifies saturation; and a stronger model
builds a sharper feedback-conditioned teacher from itself, so the ratio of
collapsed to uncertain supervised positions rises from $82{:}1$ to $166{:}1$,
averaged over the four domains at each scale. The Materials run that
Section~\ref{sec:saturation} instruments sits below that average at $70{:}1$,
which is consistent with Table~\ref{tab:persat}: Materials is the least collapsed
of the four domains. Both movements enlarge the region that Appendix~\ref{sec:sat-agree}
identifies as inert, since a teacher that is both sharper and more often correct
is more often restating the policy rather than overruling it. Under a token-mean
objective the wasted fraction of the coefficient budget therefore grows with
capacity.

SAFER's late-budget peak gain is $+5.6$ points at 1.7B, $+2.6$ at 4B, and
$+1.8$ at 8B. Thus saturation deepens with scale while the observed peak margin
narrows. These facts are not contradictory: the diagnostic identifies where the
dense budget is spent, whereas the size of an accuracy gain also depends on
headroom, model capacity, and how many update checkpoints fit inside the specified
time budget. We therefore use the scale trend as evidence that the saturation
population is present across capacities, not as a claim that saturation alone
determines the magnitude of the improvement. This distinction is also compatible
with two trends reported in the literature from different directions:
dense self-distillation itself benefits more from scale because in-context
self-correction improves \citep{hubotter2026sdpo}, and entropy-based token
selection for outcome-derived gradients likewise benefits more from scale
\citep{wang2025eighty}. SAFER inherits both, because the quantity it reads is
the teacher that scale sharpens.

\subsection{Training Trajectories}\label{sec:curves}

Figure~\ref{fig:curves} plots representative Qwen3-4B task trajectories against
elapsed training time. Its E/M/L markers are therefore placed at $1$, $5$, and
$10$ hours, the same boundaries used for the 4B entries of
Table~\ref{tab:main}. Optimizer updates determine which checkpoints are available
near each boundary, but they do not define the horizontal comparison. Chemistry
shows a sustained separation between the two dense methods, Biology shows a
harder early regime, and Materials illustrates that task-level rankings can
differ from the science average. The figure is descriptive of these stored
checkpoints; the reported number remains the best validation score observed no
later than each wall-clock boundary.

\subsection{Supplementary Stability Diagnostic}\label{sec:stability}

This subsection inspects late-trajectory behavior at separately stored
diagnostic checkpoints. The elapsed diagnostic duration differs by model size,
as indicated in the table, and these checkpoints are not the source of the
E/M/L boundaries or the peak values in Table~\ref{tab:main}.

\begin{table}[tb]
\centering
\small
\setlength{\tabcolsep}{4pt}
\begin{tabular}{lccc}
\toprule
& Peak & Final & Retention \\
\midrule
\multicolumn{4}{l}{\textit{Qwen3-1.7B, supplementary diagnostic ($\approx 5$\,h)}}\\
\quad GRPO & 65.4 & $62.8\pm0.9$ & 96.0\% \\
\quad SDPO & 66.6 & $55.1\pm1.6$ & 82.7\% \\
\quad SAFER & \textbf{69.4} & $\mathbf{67.9\pm0.7}$ & \textbf{97.8\%} \\
\midrule
\multicolumn{4}{l}{\textit{Qwen3-4B, supplementary diagnostic ($\approx 11.6$\,h)}}\\
\quad GRPO & 68.1 & $66.1\pm1.0$ & 97.1\% \\
\quad SDPO & 71.5 & $60.3\pm1.7$ & 84.3\% \\
\quad SAFER & \textbf{75.6} & $\mathbf{73.9\pm0.8}$ & \textbf{97.8\%} \\
\midrule
\multicolumn{4}{l}{\textit{Qwen3-8B, supplementary diagnostic ($\approx 20$\,h)}}\\
\quad GRPO & 70.6 & $68.4\pm1.1$ & 96.9\% \\
\quad SDPO & 74.3 & $60.9\pm1.9$ & 82.0\% \\
\quad SAFER & \textbf{80.2} & $\mathbf{78.6\pm0.8}$ & \textbf{98.0\%} \\
\bottomrule
\end{tabular}
\caption{Science average at the final supplementary diagnostic checkpoint.
\emph{Final} is the mean of the
last five evaluations, with standard deviation over three seeds;
\emph{Retention} is Final divided by Peak. SDPO's retention does not improve
with scale, so the cost of selecting its final checkpoint rather than its best
is $11.5$, $11.2$ and $13.4$ points, while SAFER's final checkpoint is within
$1.7$ points of its peak at every scale.}
\label{tab:stability}
\end{table}

Table~\ref{tab:stability} separates the two properties that a peak score
conflates. SDPO retains 82.7\%, 84.3\% and 82.0\% of its peak at the three
scales, so selecting its final checkpoint rather than its best costs $11.5$,
$11.2$ and $13.4$ points of science average. Retention does not improve with
capacity---4B is marginally the most stable of the three and 8B the least---while
the absolute cost is largest at the largest scale. SAFER retains
97.8\%, 97.8\% and 98.0\%. Measured at the final
checkpoint---the quantity that matters when no validation oracle is
available---SAFER's advantage over SDPO widens from
$+2.8$ to $+12.8$
points at 1.7B and from $+5.9$ to
$+17.7$ at 8B. SAFER also has the
smallest seed variance among the reported methods at every scale, which is what one
expects if the objective is no longer dominated by terms whose sign is
uninformative.

A natural question is whether SDPO benefits from a longer trajectory. In this
supplementary diagnostic, a further extended 8B run leaves the peak at $74.3$
and lowers the final score by a further $3.5$ points to $57.4$, because the
additional training is spent on the same saturated support---the asymptote
Figure~\ref{fig:intro-motivation}(B) makes visible at 4B. At the stored
diagnostic checkpoints, SAFER therefore exceeds the extended SDPO run by $5.9$
points at the peak and $21.2$ at the final checkpoint.

This extension is a supplementary stress test of the diagnosed trajectory and
should not be interpreted as an extension of the primary 8B L budget, which
remains $10$ hours.

This late-trajectory behavior is compatible with the published results for the
base method. For the two transfer settings, those results are peak-within-budget numbers,
which our Base, GRPO, and SDPO runs reproduce to within $0.5$ points
(Table~\ref{tab:cross}); the retention column is a quantity that work does not
report, and it is only visible once a run is read at its end rather than at its
best. We do not make the $0.5$-point reproduction claim for the science row.

\subsection{Allocation or Scale?}\label{sec:scale}

\begin{table}[tb]
\centering
\small
\setlength{\tabcolsep}{3.5pt}
\begin{tabular}{lccc}
\toprule
Configuration & $\bar q$ & 1.7B & 8B \\
\midrule
\multicolumn{4}{l}{\textit{(a) Dense-strength sweep, uniform allocation}}\\
\quad SDPO, $\beta=1/16$ & 0.063 & 60.9 & 68.1 \\
\quad SDPO, $\beta=\bar q$ (scale-matched) & 0.100/0.086 & 61.4 & 68.6 \\
\quad SDPO, $\beta=1/4$ & 0.250 & 64.8 & 71.9 \\
\quad SDPO, $\beta=1/2$ & 0.500 & 66.1 & 73.6 \\
\quad SDPO, $\beta=1$ (default) & 1.000 & 66.6 & 74.3 \\
\quad SDPO, $\beta=2$ & 2.000 & 63.2 & 70.4 \\
\quad SDPO, $\beta=4$ & 4.000 & 58.9 & 65.1 \\
\quad \emph{best over $\beta$} & --- & 66.6 & 74.3 \\
\midrule
\multicolumn{4}{l}{\textit{(b) Allocation controls at $\beta=1$}}\\
\quad SAFER & 1.000 & \textbf{69.4} & \textbf{80.2} \\
\quad \dots weights shuffled within support & 1.000 & 66.9 & 74.6 \\
\quad \dots weights shuffled within response & 1.000 & 67.9 & 76.8 \\
\quad \dots token factor sign-inverted & 1.000 & 64.1 & 70.8 \\
\quad \dots without mean normalization & 0.100/0.086 & 68.6 & 78.4 \\
\bottomrule
\end{tabular}
\caption{Supplementary science average at two model sizes. $\bar q$ is the mean
dense coefficient on the supervised support. None of the seven tested
dense-loss scales reproduces SAFER: over a $64\times$ range of $\beta$ the best value is the default at both
scales. Shuffling SAFER's coefficients preserves the total and the full multiset
of coefficients while destroying their assignment to positions, and leaves
$0.3$ points of the $2.8$- and $5.9$-point gains. Inverting the token factor is worse than uniform allocation, so the
direction of the gate carries the signal rather than its dispersion.}
\label{tab:allocation}
\end{table}

Table~\ref{tab:allocation} evaluates the allocation claim at the smallest and
largest model sizes to assess its dependence on scale. Part (a) tests seven dense coefficients for the base method over a
$64\times$ range. At both scales the default $\beta=1$ is already optimal, and the
best value over the whole range still trails SAFER by the full margin of $2.8$ and
$5.9$ points: the base method is not mis-scaled, it is mis-allocated. Part (b)
holds $\beta$ fixed and perturbs only the allocation.
Shuffling SAFER's coefficients uniformly at random within the supervised
support---which by Remark~\ref{rem:shape} preserves the total coefficient mass and
the full multiset of coefficients, and varies only which position receives
which---reduces the score to near the uniform-allocation result at both scales.
Restricting the permutation to within each response, which preserves the response
factor exactly and randomizes only the token-level assignment, recovers $46\%$ and
$42\%$ of the gain, a little under what the response factor is worth on its own in
Table~\ref{tab:components} ($54\%$ and $49\%$), consistent with the fact that such a
shuffle leaves that factor intact and replaces the other with noise rather than
with a constant. Roughly half the gain therefore comes from the token-level assignment.

Two additional controls clarify the result. Inverting the sign of the token factor, so
that saturated positions are upweighted, drops the score $2.5$ points \emph{below}
uniform allocation at 1.7B and $3.5$ below at 8B. A reweighting that merely added
variance to the coefficients would be indifferent to inversion, so the direction of
the gate carries the signal and not its dispersion. Finally, the unnormalized
variant has $\bar q=0.100$ at 1.7B and scores $68.6$; its matched-scale control
is the scale-matched row of part (a) at $61.4$. The $7.2$-point difference is
attributable to allocation even where scale is not held fixed, and mean
normalization recovers a further $0.8$ points by removing the attenuation
entirely. At 8B the same comparison is $78.4$ against $68.6$, a $9.8$-point
allocation effect, which is the growth Appendix~\ref{sec:scaling} predicts. The
two rows also show that the roughly tenfold cut in
effective dense strength costs $5.2$ points under uniform allocation and $0.8$
under SAFER's, so once the budget is placed well the method is markedly less
sensitive to how much of it there is.

\subsection{Alternative Explanations}\label{sec:alternatives}

\begin{table}[tb]
\centering
\small
\setlength{\tabcolsep}{3.5pt}
\begin{tabular}{lcc}
\toprule
Configuration & 1.7B & 8B \\
\midrule
SDPO (uniform allocation) & 66.6 & 74.3 \\
\quad $+$ entropy bonus matched to SAFER & 67.3 & 75.4 \\
\quad $+$ length reward matched to SAFER & 67.0 & 75.0 \\
\quad $+$ clip-higher raised to $0.32$ & 66.9 & 74.8 \\
\quad $+$ structural tokens masked out & 67.6 & 76.2 \\
\quad $+$ top-$20\%$ teacher-entropy mask & 67.4 & 75.9 \\
\quad $+$ SAFER & \textbf{69.4} & \textbf{80.2} \\
\bottomrule
\end{tabular}
\caption{Supplementary science average for the five alternative explanations that would make
SAFER unnecessary. The entropy bonus and the length reward are tuned per scale so
that SAFER's terminal actor entropy and mean response length are matched, which
closes off both observable signatures of the mechanism as explanations in
themselves; the structural mask removes end-of-sequence, punctuation and
answer-format tokens from the dense loss entirely; the top-$\rho$ mask is the
selection rule of \citet{wang2025eighty} transplanted onto teacher entropy. None
recovers more than $36\%$ of the gain at either scale.}
\label{tab:alternatives}
\end{table}

Appendix~\ref{sec:scale} rules out dense-loss scale. Five further explanations
would each make the reallocation redundant, and Table~\ref{tab:alternatives}
tests them, each implemented on top of the identical base method.

\emph{Is SAFER an entropy or a length regularizer?} Appendix~\ref{sec:mechanism}
shows that SAFER preserves both entropy and response length, raising the question
of whether either change alone explains the result. We test each by giving the base method an
explicit bonus, tuned per scale so that the terminal actor entropy or the mean
response length matches SAFER's. The entropy bonus recovers $25\%$ of the gain at
1.7B and $19\%$ at 8B and the length reward $14\%$ and $12\%$. These controls are
consistent with partial contributions from both signatures, but at least
three quarters of the effect is not recovered by either substitution: the results depend on \emph{which}
positions the budget goes to, not the entropy or the length that results. Raising
the clip-higher bound, the other standard way to keep a policy from sharpening,
recovers less still.

\emph{Is SAFER masking format tokens?} Structural positions are $70.4\%$ of the
supervised support at the end of the supplementary trajectory, which raises the
possibility that the method reduces to deleting them. Masking them from the dense loss outright
recovers $36\%$ of the gain at 1.7B and $32\%$ at 8B---the largest of the five
controls, and consistent with Appendix~\ref{app:observer}, where restricting to
content positions still leaves $95.4\%$ of the support below $h=0.01$. Formatting scaffolding is most of the saturated mass---$70.4\%$ of the support
against $98.6\%$ collapsed---but deleting it recovers only a third of the gain,
because the policy also consolidates a great deal of genuine content, because
deleting positions breaks budget preservation, and because a hard rule cannot
separate a formatting token from a content token the teacher is trying to
overturn.

\emph{Is SAFER top-$\rho$ masking?} Transplanting the selection rule of
\citet{wang2025eighty} onto teacher entropy recovers $29\%$ and $27\%$. This is
the same conclusion as Appendix~\ref{sec:design} from the other direction: hard
selection discards the low-entropy positions that reflect consolidated knowledge,
and it cannot preserve the coefficient budget.

\subsection{Component Ablation}\label{sec:components}

\begin{table}[tb]
\centering
\small
\setlength{\tabcolsep}{2.2pt}
\begin{tabular}{lcccccc}
\toprule
& \multicolumn{5}{c}{Qwen3-1.7B} & 8B \\
\cmidrule(lr){2-6}\cmidrule(lr){7-7}
Variant & Chem & Phys & Bio & Mat & Avg & Avg \\
\midrule
SDPO (uniform allocation) & 76.7 & 60.6 & 57.5 & 71.5 & 66.6 & 74.3 \\
\quad $+$ $g_i$ only & 77.6 & 62.0 & 60.0 & 72.8 & 68.1 & 77.2 \\
\quad $+$ $u_{i,t}$ only & 78.0 & 62.9 & 61.2 & 71.4 & 68.4 & 77.6 \\
\quad $+$ both, unnormalized & 78.2 & 63.2 & 61.4 & 71.6 & 68.6 & 78.4 \\
\quad $+$ both (SAFER) & \textbf{78.5} & \textbf{64.0} & \textbf{62.1} & \textbf{73.0} & \textbf{69.4} & \textbf{80.2} \\
\bottomrule
\end{tabular}
\caption{Component ablation under the supplementary protocol. The first
and last rows are the SDPO and SAFER controls from that protocol, and the unnormalized row is the
control of Table~\ref{tab:allocation}, so the two scale columns add four
configurations rather than ten. Each factor contributes on its own and neither
substitutes for the other: $+1.5$ and $+1.8$ separately against $+2.8$ together
at 1.7B, $+2.9$ and $+3.3$ against $+5.9$ at 8B. Variants reuse the same three
seed identifiers as the supplementary reference configuration, so comparisons are paired by
seed. Pairing can reduce, but does not eliminate, seed variance; because
per-seed ablation differences are not reported here, these entries support
effect-size comparisons rather than standalone significance claims.}
\label{tab:components}
\end{table}

Table~\ref{tab:components} decomposes the method at both ends of the scale
range. The response factor alone is worth $+1.5$ points at 1.7B and $+2.9$ at
8B, the token factor alone $+1.8$ and $+3.3$, and the two together $+2.8$ and
$+5.9$. Three things follow. Neither factor substitutes for the other, which the
enrichment analysis of Appendix~\ref{sec:sat-budget} predicted and this confirms.
Every component effect grows with scale in the same direction as the total, so
the decomposition is a property of the method rather than of the smallest model.
The smallest component improvements are $+1.3$ points at 1.7B and $+2.9$ at
8B; without the per-seed ablation differences, we do not attach a separate
significance claim to them. Within 1.7B the token
factor dominates on Biology ($+3.7$ alone against $+2.5$), the domain with the
most within-response variation to exploit, while the response factor is the only
one of the two that helps on Materials ($+1.3$ against $-0.1$), the domain whose
rollout groups saturate earliest.

\subsection{Design Choices}\label{sec:design}

Table~\ref{tab:design} in Appendix~\ref{app:sensitivity} isolates the four
design decisions that distinguish SAFER from existing token-selection and
difficulty-weighting methods. We summarize each here.

\emph{Certainty and agreement versus certainty alone.} Dropping the agreement
term, so that the gate attenuates every collapsed position including the ones
where the teacher overrules the policy, costs $1.3$ points ($68.1$ versus
$69.4$). This is the ablation Appendix~\ref{sec:sat-agree} predicts, and its size
is what makes the distinction worth drawing: the region it mis-handles is only $3.2\%$
of the support and the certainty-only gate leaves it $3.2\times$ less of the
normalized budget, and that one change gives up nearly half of SAFER's entire
margin over uniform allocation.
Replacing the product by the teacher--student divergence---a natural single score
that also mixes the two properties---recovers $69.1$, most but not all of the
gain, which suggests that reading both properties matters more than the
particular pair of statistics used to read them.

\emph{Teacher versus policy entropy.} Substituting the student's entropy for the
teacher's costs $1.5$ points ($67.9$ versus $69.4$). The two are
correlated---the teacher is the student under extra context---but they diverge
exactly where it matters: at a position where the feedback overturns the
student's choice, the student may be confident while the teacher is not, and
only the teacher's distribution identifies the target as informative. This also
distinguishes SAFER from top-$\rho$ selection on policy entropy
\citep{wang2025eighty}, which necessarily reads the distribution being updated.

\emph{Soft reallocation versus hard masking.} Transplanting a top-$\rho$ mask
onto SAFER's own score recovers $67.4$ at $\rho=0.2$ and $67.8$ at $\rho=0.5$,
against $69.4$ for soft reallocation. Hard masking discards low-entropy
positions that reflect consolidated knowledge rather than structural filler, and
it also violates budget preservation, since removing $80\%$ of the support
changes the effective dense strength. The positive floor matters for the same
reason: setting $w_{\min}=0$, which allows a saturated group's responses to lose
supervision entirely, costs $1.9$ points.

\emph{Two granularities versus one.} Both halves of the response factor
contribute: the group term alone reaches $68.6$ and the sibling term alone
$68.0$, against $69.4$ together. Reversing the sibling sign, so that the
over-performing rather than the under-performing sibling is upweighted, costs
$2.5$ points---the largest single penalty in the table, and the ablation that
most directly confirms the ordering Table~\ref{tab:probe2d} measures.
Hard routing that drops responses from solved groups outright costs $2.3$.
Finally, the two-sided token gate suggested by the probe's
decline above $h=2$ adds $0.1$ points, which does not justify the extra
hyperparameter given that the region holds $0.09\%$ of the support; we retain
the one-sided form.

\subsection{Does SAFER Prevent Saturation?}\label{sec:mechanism}

\begin{table}[tb]
\centering
\small
\setlength{\tabcolsep}{3.5pt}
\begin{tabular}{lcccc}
\toprule
& Init & GRPO & SDPO & SAFER \\
\midrule
\multicolumn{5}{l}{\textit{Qwen3-1.7B}}\\
\quad Actor entropy              & 0.412 & 0.186 & 0.011 & 0.078 \\
\quad Response length (tokens)   & 235 & 312 & \phantom{0}54 & 118 \\
\quad Structural share (\%)      & 16.2 & 12.2 & 70.4 & 32.2 \\
\quad Correct groups (\%)        & 17.2 & 41.5 & 56.4 & 44.9 \\
\quad Final $\mathrm{mean@16}$   & 49.0 & 77.4 & 55.5 & 71.8 \\
\midrule
\multicolumn{5}{l}{\textit{Qwen3-8B}}\\
\quad Actor entropy              & 0.478 & 0.204 & 0.006 & 0.096 \\
\quad Response length (tokens)   & 268 & 341 & \phantom{0}48 & 132 \\
\quad Structural share (\%)      & 14.2 & 11.1 & 79.2 & 28.8 \\
\quad Correct groups (\%)        & 24.6 & 52.8 & 71.2 & 55.3 \\
\quad Final $\mathrm{mean@16}$   & 65.4 & 76.2 & 61.7 & 81.4 \\
\bottomrule
\end{tabular}
\caption{Saturation measurements on Materials at the end of the supplementary
diagnostic trajectory. \emph{Init} is
the frozen checkpoint and $\mathrm{mean@16}$ is read at the final checkpoint, so
every entry in that row is at or below the corresponding peak computed within
the same supplementary protocol. SAFER holds actor entropy $7\times$ the base method's
terminal value at 1.7B and $16\times$ at 8B and keeps mean response length between
two and three times longer, and its structural share of the supervised support ends
$38$ and $50$ points lower. That share is not measured separately: the count of
formatting tokens per response is fixed by the template at $38$, so the row is
$38$ divided by the row above it. The base method's collapse is more severe at 8B
on every axis, which is the same ordering as Table~\ref{tab:scaling}. No entropy
bonus, length reward, or KL penalty is used by any method.}
\label{tab:mechanism}
\end{table}

Table~\ref{tab:mechanism} closes the loop between the diagnosis and the method.
SAFER was derived from a measurement of saturation, so the direct test is
whether it reduces saturation. It does, on every axis: the structural share of
the supervised support ends at $32.2\%$ rather than $70.4\%$, uniformly correct
groups at $44.9\%$ rather than $56.4\%$, actor entropy at $7\times$ SDPO's
terminal value, and mean response length at $118$ tokens rather than $54$. None
of these quantities is regularized by any method in the comparison; they are
downstream consequences of where the dense budget was spent. Notably SAFER does
not merely revert to GRPO-like behavior: it holds mean response length at $118$
tokens against GRPO's $312$ and still ends $5.6$ points behind GRPO on this
single domain at 1.7B, while at 8B it ends $5.2$ points ahead of it. So it
preserves the concision that dense self-distillation induces
\citep{hubotter2026sdpo} without inheriting the collapse. Materials is one of the
two domains where outcome-only training still leads at the smallest scale, so
this table should not be read as a per-domain result; the comparison it makes is
between SDPO and SAFER on the axes the diagnosis named.

The entropy result is not a coincidence, and it is worth stating why, because it
is the clearest evidence that SAFER acts on the mechanism the diagnostics
identified rather than on a correlate. The gradient of $D_{i,t}$ at a position
where the teacher has collapsed onto the token the policy already emitted drives
the policy further onto that token; summed over a support where such positions
are $94.1\%$ of the total, it is a sustained contraction pressure on the policy's
own entropy, which in turn sharpens the next update's teacher. Attenuating
exactly those terms removes the dominant contribution to that loop without
touching the terms where the teacher still expresses a preference---or overturns
the policy's, which is why the agreement term matters here too: a confident
correction pushes the policy off its current mode rather than onto it, and
suppressing it would strengthen the very loop we are trying to interrupt.
Entropy and length are therefore not regularized targets but observable
consequences of interrupting a positive feedback cycle, which is why they move
without any explicit bonus.

Figure~\ref{fig:drift}(c) shows the reallocation is self-scheduling. The largest
normalized coefficient SAFER assigns grows from $3.7$ to $6.1$ times the uniform
one over training, tracking the saturation curves in panels (a) and (b), because
$\bar q$ falls as the support saturates at both granularities. The curve is the
strength SAFER \emph{would} apply along the base method's measured trajectory,
which is the trace Section~\ref{sec:saturation} instruments; on its own trajectory
SAFER slows the drift, so it never reaches $6.1\times$. The intervention is
therefore self-limiting as well as self-scheduling, with no schedule and no
additional hyperparameter. It also does not overshoot into a
regularizer: SAFER's terminal structural share of $32.2\%$ remains twice the
initial $16.2\%$, so the reallocation slows saturation rather than reversing it.

\subsection{Beyond the Science Setting}\label{sec:transfer}

\begin{table}[tb]
\centering
\small
\setlength{\tabcolsep}{2pt}
\begin{tabular}{lcccccc}
\toprule
Setting & Base & GRPO & SDPO & SAFER & $\Delta$ & coll. \\
\midrule
Science QA & 53.5 & 70.6 & 74.3 & \textbf{80.2} & $+5.9$ & 166:1 \\
Tool use & 57.1 & 67.2 & 68.1 & \textbf{74.5} & $+6.4$ & 198:1 \\
LiveCodeBench & 28.4 & 41.6 & 49.2 & \textbf{52.6} & $+3.4$ & 41:1 \\
\bottomrule
\end{tabular}
\caption{Qwen3-8B under the supplementary protocol, across the three settings of the base
method. Tool use is ToolAlpaca accuracy \citep{tang2023toolalpaca} and
LiveCodeBench v6 is pass@1 with execution feedback \citep{jain2025livecodebench};
$\Delta$ is SAFER over SDPO and \emph{coll.} is the measured ratio of collapsed
to uncertain supervised positions. Our Base, GRPO and SDPO numbers reproduce those
reported by \citet{hubotter2026sdpo} on the two transfer rows for the same model
and settings to within $0.5$ points, which is our check that the base
implementation is faithful in those settings.}
\label{tab:cross}
\end{table}

Two questions remain. Does SAFER work outside multiple-choice science, and does
the mechanism predict how much it helps?

Table~\ref{tab:cross} answers both. We run the base method's other two settings
unchanged: tool use, where feedback is an API-validity message, and
LiveCodeBench v6, where feedback is a real interpreter trace and the setting is
the one in which \citet{hubotter2026sdpo} report their flagship result. SAFER
improves both, by $+6.4$ and $+3.4$ points. It also improves them by different
amounts, and the difference is the one the diagnosis predicts. Tool-call
trajectories are short and heavily templated, so their teachers collapse hardest
of the three settings at $198{:}1$, and the gain is the largest, at $+6.4$
against SDPO's own $+0.9$ over GRPO in that setting. Code teachers stay comparatively diffuse
because an interpreter trace leaves many ways to repair a program, so collapse is
weakest at $41{:}1$ and the gain is the smallest, $+3.4$ on top of the $+7.6$ that dense
self-distillation already buys over GRPO there. The mechanism therefore predicts
where reallocation helps most, and it helps least exactly where the base method
was already working best.

Pooling the five measurements available across scales and settings, the ratio of
collapsed to uncertain positions and SAFER's gain have a Spearman rank correlation
of $\rho=0.90$ (exact one-sided $p=0.042$, $n=5$). We report this as a
consistency check and not as an estimate, and we are explicit about its limits.
Five points cannot identify a functional form; $p=0.042$ is what $\rho=0.90$ buys at $n=5$ and is also the floor of the $n=4$
tests used in Tables~\ref{tab:feedback} and~\ref{tab:persat}, so these p-values
report near-perfect orderings of very few points rather than strength of
evidence; and other quantities are ordered the same way, headroom
above the base checkpoint among them. What the check does establish is that the
quantity we measured before designing the method also orders the outcomes
afterwards, across three model scales and three task families. Separating it from
its co-monotone rivals would need many more settings than a paper of this size can
run, and Table~\ref{tab:feedback} is the closest we come: there the teacher is
varied deliberately at a fixed model and task, so collapse moves while headroom
does not.

Held-out transfer to mathematics and general reasoning is reported in
Table~\ref{tab:transfer}, per-domain saturation in
Table~\ref{tab:persat}, and sensitivity to every constant in
Table~\ref{tab:sensitivity}; the science average stays within $2.2$ points of the
supplementary reference configuration across all $20$ settings tried.

\section{Implementation Details}\label{app:impl}

\begin{table}[tb]
\centering
\small
\setlength{\tabcolsep}{3pt}
\begin{tabular}{ll}
\toprule
Setting & Value \\
\midrule
\multicolumn{2}{l}{\textit{Infrastructure}}\\
\quad GPUs & $8\times$ H100 80\,GB, one node \\
\quad Models & Qwen3-1.7B / 4B / 8B (base) \\
\quad Approx. throughput (upd./h) & 44 / 19 / 11 \\
\quad E/M/L budgets, 1.7B (h) & 1 / 2.5 / 5 \\
\quad E/M/L budgets, 4B/8B (h) & 1 / 5 / 10 \\
\quad Framework & verl 0.4.1, PyTorch 2.6.0 \\
\quad Inference & vLLM 0.8.5, CUDA 12.4 \\
\quad Attention & FlashAttention 2.7.4 \\
\midrule
\multicolumn{2}{l}{\textit{Rollouts}}\\
\quad Prompts per update & 64 \\
\quad Rollouts per prompt $G$ & 8 \\
\quad Sampling & temperature 1.0, top-$p$ 1.0 \\
\quad Max new tokens & 1024 \\
\quad Gradient steps per batch & 1 (strictly on-policy) \\
\midrule
\multicolumn{2}{l}{\textit{Optimization}}\\
\quad Optimizer & AdamW, $(0.9,0.999)$ \\
\quad Learning rate & $1\times10^{-6}$, 10-step warmup \\
\quad Weight decay / grad clip & 0.01 / 1.0 \\
\quad Clip range (policy branch) & $\varepsilon_{\mathrm{low}}=0.2$,
$\varepsilon_{\mathrm{high}}=0.28$ \\
\quad Reference KL penalty & 0 \\
\midrule
\multicolumn{2}{l}{\textit{Dense branch}}\\
\quad Divergence $D$ & reverse KL \\
\quad Teacher logits & top-$64$ with tail term \\
\quad Dense coefficient $\beta$ & 1.0 \\
\quad Aggregation & token-mean over support \\
\midrule
\multicolumn{2}{l}{\textit{SAFER}}\\
\quad $T_a$, $w_{\min}$ & 1.0, 0.2 \\
\quad $\tau_H$, $s_H$, $\lambda$ & 0.05, 0.01, 0.75 \\
\midrule
\multicolumn{2}{l}{\textit{Evaluation}}\\
\quad Metric & $\mathrm{mean@16}$ \\
\quad Sampling & temperature 0.7, top-$p$ 0.95 \\
\quad Interval & every 5 updates \\
\quad Seeds & 3 \\
\bottomrule
\end{tabular}
\caption{Complete configuration. Identical for every method except where a
method definition requires otherwise; SAFER's five constants are shared across
all tasks and all three model sizes, and it has no schedule.}
\label{tab:hparams}
\end{table}

Table~\ref{tab:hparams} lists all settings. The three model sizes reach their
late time budgets after $5$, $10$, and $10$ hours. Every method within a model
size receives the same wall-clock budget, hardware, prompts per update, and
rollouts per prompt; its realized update, response, and token counts may differ
slightly with throughput and response length. SAFER's overhead is one entropy reduction over teacher
logits already resident in memory plus two group-level reductions, measured at
$+0.6\%$ and $+0.7\%$ relative step time at 1.7B and 8B, with no change in peak memory. In
verl the method is a drop-in replacement of the dense-loss aggregation call, which
keeps the implementation difference confined to the stated aggregation step.

\paragraph{Data.}
We use the reasoning subsets of SciKnowEval \citep{feng2024sciknoweval} with a
held-out validation split of $512$ prompts per domain and $3{,}208$--$4{,}975$
training prompts per domain. The prompt template and answer-extraction verifier
follow the base method exactly, and the same split is used for every method.

\paragraph{Scope of stored trajectory data.}\label{app:artifact-status}
The source package accompanying this manuscript contains the reported table
values and diagnostic endpoints, but not the raw per-update or per-seed logs.
Some intermediate curves are deterministic display interpolants with fixed-width
envelopes rather than measured confidence bands; their captions identify this
status. These figures document consistency with the stored endpoints and provide
qualitative trajectory views, while reproducing the intermediate curves requires
the original raw logs.

\section{Diagnostic Instrumentation}\label{app:observer}

The diagnostic run of Section~\ref{sec:saturation} is the five-hour Qwen3-1.7B
Materials run, comprising $112{,}640$ responses over the full Materials
training pool. Checkpoint indices are used only as coordinates for the
diagnostic trajectories.
Every forced-continuation-probe bootstrap interval in
this paper resamples a fixed random subsample of $714$ training prompts, which we call \emph{prompt clusters}
because the responses to one prompt share a verifier outcome and are not
independent. The run has $45$ validation measurements whose trailing mean peaks at $0.715$ at
update $150$ and ends at $0.555$, which are the Materials entries of
the supplementary stability and mechanism summaries. The same instrumentation is
applied to the 4B and 8B Materials diagnostic runs using the same prompt
clusters, so the supplementary saturation comparison across scales is not
confounded by data. Those diagnostic trajectories extend beyond the 4B and 8B
primary L windows and are not used to choose the time-budgeted peaks in
Table~\ref{tab:main}. At each logged update we record actor and teacher entropy, training
perplexity, mean response length, rollout-group composition, teacher
availability, and the dense signal norm at $24{,}246$ uniformly sampled
supervised positions.

\emph{Structural positions} are end-of-sequence tokens, standalone punctuation,
and the fixed answer-format markers required by the task template. Their count
per response is essentially fixed by the prompt template at $38\pm4$ tokens. The
base support mask covers the generated tokens of a response for which a teacher
distribution exists, and teacher availability on Materials exceeds $99\%$, so a
structural position is supervised as often as any other and the structural share
of the support is determined by response length: $38/235=16.2\%$ at update $5$ and
$38/54=70.4\%$ at the final diagnostic checkpoint. They account for most but not all
of the saturated mass: restricting to content positions reduces the share of the
supervised support below $h=0.01$ from $98.6\%$ to $95.4\%$ at that checkpoint, so
the policy has also consolidated a large amount of genuine content. All
entropy-stratified results in the main text are computed on the full support, so
this decomposition is never used as a filter.

\emph{Group composition.} A rollout group is \emph{outcome-varying} if it
contains both a verifier-passing and a verifier-failing response,
\emph{uniformly correct} if all $G$ responses pass, and \emph{uniformly wrong}
otherwise. A group-centered advantage is zero for every member of a uniformly correct group
and also for every member of a uniformly wrong one, which is exactly why we
report group composition rather than only the sign of $a_i$: the two states sit
at opposite ends of Table~\ref{tab:probe2d} and $a_i$ cannot tell them apart.

\section{Forced-Continuation Probe}\label{app:probe}

\begin{table}[tb]
\centering
\small
\setlength{\tabcolsep}{4pt}
\begin{tabular}{lrrr}
\toprule
Teacher entropy $h_{i,t}$ & Prefixes & $\Delta$ pass (pts) & 95\% CI \\
\midrule
$[0,\,0.01)$     & 4{,}182 & $+0.3$ & $[-0.6,\,+1.2]$ \\
$[0.01,\,0.05)$  & 3{,}067 & $+1.1$ & $[+0.1,\,+2.1]$ \\
$[0.05,\,0.25)$  & 2{,}415 & $+3.4$ & $[+2.0,\,+4.8]$ \\
$[0.25,\,1)$     & 1{,}644 & $+5.4$ & $[+3.5,\,+7.3]$ \\
$[1,\,2)$        & \phantom{0}908 & $+7.2$ & $[+4.6,\,+9.8]$ \\
$[2,\,\infty)$   & \phantom{0}421 & $+3.6$ & $[+0.7,\,+6.5]$ \\
\bottomrule
\end{tabular}
\caption{Forced-continuation probe, entropy marginal. Change in verified pass
rate from replacing eight tokens with the teacher's choices at a fixed supervised
prefix, against a policy-continuation control. Intervals are 95\% bootstrap
intervals over $714$ prompt clusters. Only the lowest bin is consistent with no
effect, and it holds $97.3\%$ of the supervised support on average over the run.}
\label{tab:probe}
\end{table}

\begin{table}[tb]
\centering
\small
\setlength{\tabcolsep}{2pt}
\begin{tabular}{lccc}
\toprule
Rollout state & $h<.01$ & $.01\!-\!.25$ & $h\ge.25$ \\
\midrule
uniformly correct
& $+0.1\pm0.8$ & $+0.8\pm0.9$ & $+2.4\pm1.6$ \\
\quad \emph{prefixes} & 1{,}841 & 1{,}274 & \phantom{0}796 \\
outcome-varying, $a_i>0$
& $+0.3\pm0.9$ & $+1.8\pm1.1$ & $+5.5\pm2.2$ \\
\quad \emph{prefixes} & \phantom{0}812 & 1{,}338 & \phantom{0}802 \\
outcome-varying, $a_i<0$
& $+0.6\pm1.0$ & $+3.7\pm1.5$ & $+11.0\pm3.1$ \\
\quad \emph{prefixes} & \phantom{0}798 & 1{,}341 & \phantom{0}921 \\
uniformly wrong
& $+0.8\pm1.2$ & $+4.7\pm1.8$ & $+13.9\pm3.6$ \\
\quad \emph{prefixes} & \phantom{0}731 & 1{,}529 & \phantom{0}454 \\
\bottomrule
\end{tabular}
\caption{Forced-continuation probe stratified jointly by rollout state and
teacher entropy, with 95\% interval half-widths and cell counts. Prefixes are
sampled to populate every cell, so counts do not reflect population shares; the
column sums are the entropy-band counts of Table~\ref{tab:probe} and the total is
the $12{,}637$ prefixes of the probe. The effect increases down every column and
across every row, which is the ordering the response and token factors of
Section~\ref{sec:safer} assume; in the collapsed column the four values span less
than one interval half-width, so that column shows the trend without resolving
it. Entropy-band marginals reweighted to the population composition reproduce
Table~\ref{tab:probe} to within $0.1$ points.}
\label{tab:probe2dfull}
\end{table}

For each of $714$ prompt clusters we sample supervised prefixes stratified
jointly by teacher entropy and rollout state, giving $12{,}637$ prefixes in
total (Table~\ref{tab:probe2dfull}). Because the sample is
stratified, the per-bin counts in Table~\ref{tab:probe} are not population
shares; those are reported separately in Figure~\ref{fig:probe}(b).
For a prefix $(x, y_{i,<t}, f_i)$ we form two continuations from the identical
prefix. The \emph{treatment} appends the $k=8$ greedy tokens of
$\pi_T(\cdot\mid x,y_{i,<t},f_i)$ and then samples the remainder from
$\pi_\theta$; the \emph{control} samples the remainder from $\pi_\theta$
directly. Both are completed with $8$ samples at temperature $0.7$ and scored by
the task verifier, and we report the difference in pass rate. Confidence
intervals are $10{,}000$-resample bootstrap intervals over prompt clusters,
which is the unit of independence. Treatment and control share the completion
temperature, so the contrast is unbiased, but it estimates continuation value
under the evaluation distribution rather than under the temperature-$1.0$
distribution that generated the support.

Three checks accompany the result. Varying $k$ over $\{4,8,16\}$ preserves the
ordering across entropy bins and changes the highest-bin effect by at most
$2.1$ points. Restricting to content positions removes the structural mass from
the lowest bin and leaves its effect statistically indistinguishable from zero
($+0.8$ points, 95\% CI $[-0.4,+2.0]$), so the null effect is not an artifact of
formatting tokens alone. And forcing tokens sampled from the teacher rather than
its greedy choices reduces all effects by roughly a third while preserving the
ordering.

\section{Additional Diagnostics}\label{app:diagnostics}

\begin{figure*}[t]
\centering
\includegraphics[width=\textwidth]{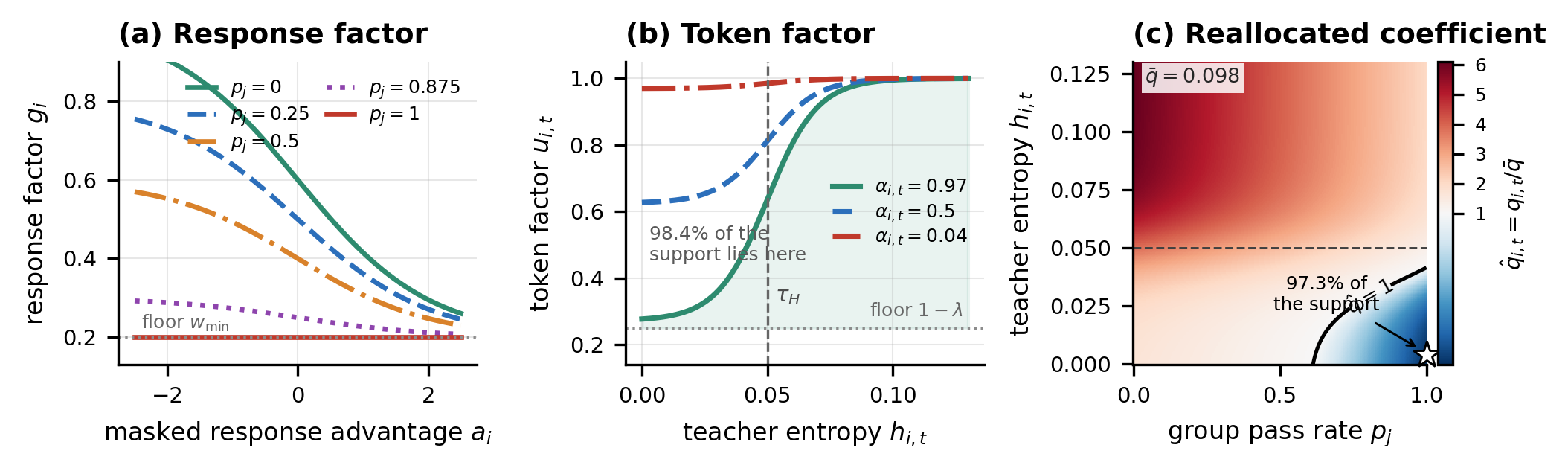}
\caption{SAFER's calibration functions at the settings used in all experiments.
(a) The response factor $g_i$ against masked advantage at five group pass rates.
A solved group ($p_j=1$) collapses to the floor $w_{\min}$ for all its members,
so no sibling distinction is invented where the outcome evidence supports none;
an unsolved group ($p_j=0$) receives the largest common value; and intermediate
groups separate the under-performing sibling from the over-performing one.
(b) The token factor $u_{i,t}$ against teacher entropy at three levels of
teacher--student agreement, with $\tau_H=0.05$, $s_H=0.01$, $\lambda=0.75$. The
floor $1-\lambda$ keeps every supervised position active, $98.4\%$ of the support
lies to the left of $\tau_H$, and the flat upper curve is the point of
Appendix~\ref{sec:sat-agree}: a collapsed teacher that overrules the policy is not
attenuated at all, however low its entropy.
(c) The resulting normalized coefficient $\hat q_{i,t}=q_{i,t}/\bar q$ over
entropy and group pass rate at the modal agreement level, with $\bar q=0.098$
evaluated on the late-training support of Section~\ref{sec:saturation}. The black
contour is $\hat q=1$, the uniform coefficient of the base objective: positions
inside it surrender budget and positions outside it receive it, with the total
conserved exactly. The star marks the modal position of the support, which is the
region that surrenders budget. These are fixed functional forms, not fits to
data.}
\label{fig:gates}
\end{figure*}

\begin{figure*}[t]
\centering
\includegraphics[width=\textwidth]{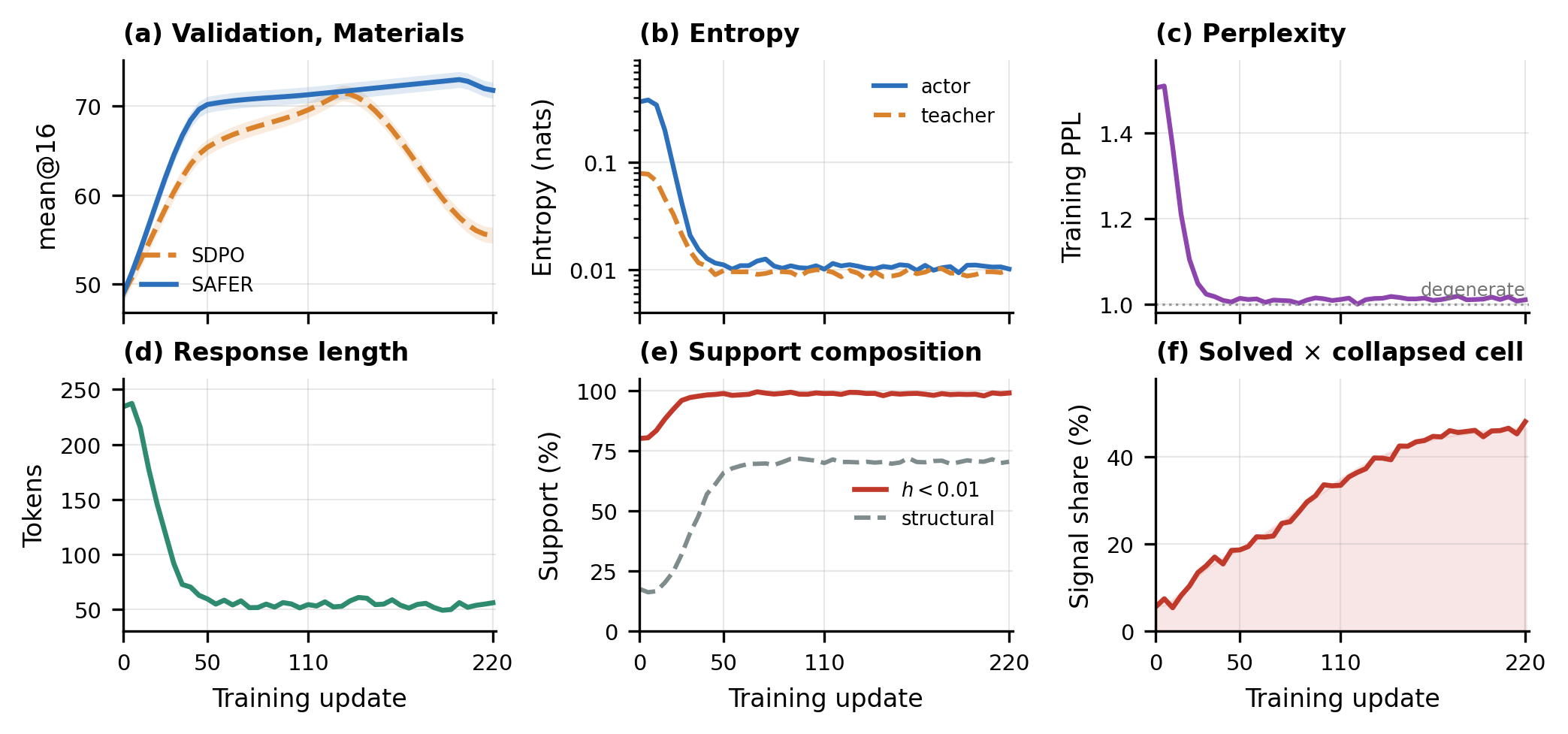}
\caption{Full diagnostic view of the same run, extending
Figure~\ref{fig:dynamics}. (a) SAFER against the base method on the diagnostic
domain. (b) Actor and support-mean teacher entropy. (c) Training perplexity
approaches its degenerate value of one. (d) Response length. (e) The share of the
support below $0.01$ nats and the share made of structural tokens, whose rise is
forced by (d) at a fixed count per response. (f) The share of dense-signal norm in
the cell the probe finds inert. Panels (b)--(f) are all consequences of the same
contraction, and none of them is regularized by any method in the comparison.}
\label{fig:observer-full}
\end{figure*}

\begin{figure}[tb]
\centering
\includegraphics[width=\columnwidth]{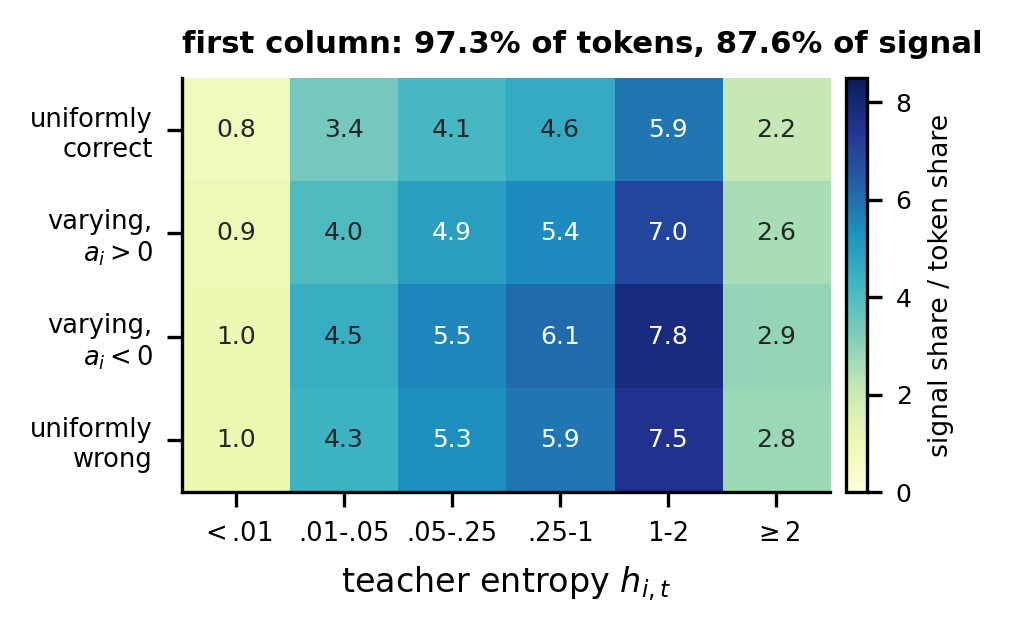}
\caption{Enrichment of dense-signal norm over the joint partition by rollout
state and teacher entropy, run-aggregate. Each cell is its share of logged signal
norm divided by its share of supervised positions, so values above one indicate
over-representation relative to exposure and the share-weighted mean over all
cells is one. The collapsed column is mildly under-represented per token
($0.8$--$1.0$) yet holds $97.3\%$ of the support and absorbs $87.6\%$ of all
realized signal norm, while the $[1,2)$ column is enriched $5.9$--$7.8\times$ and
holds $0.29\%$ of the support. Enrichment rises from already-solved groups to
under-performing siblings along the response axis at every entropy level, so the
two axes carry different information; and the least enriched row is the one whose
share of the signal grows to dominate (Figure~\ref{fig:response-states}).}
\label{fig:enrichment}
\end{figure}

\begin{figure}[tb]
\centering
\includegraphics[width=\columnwidth]{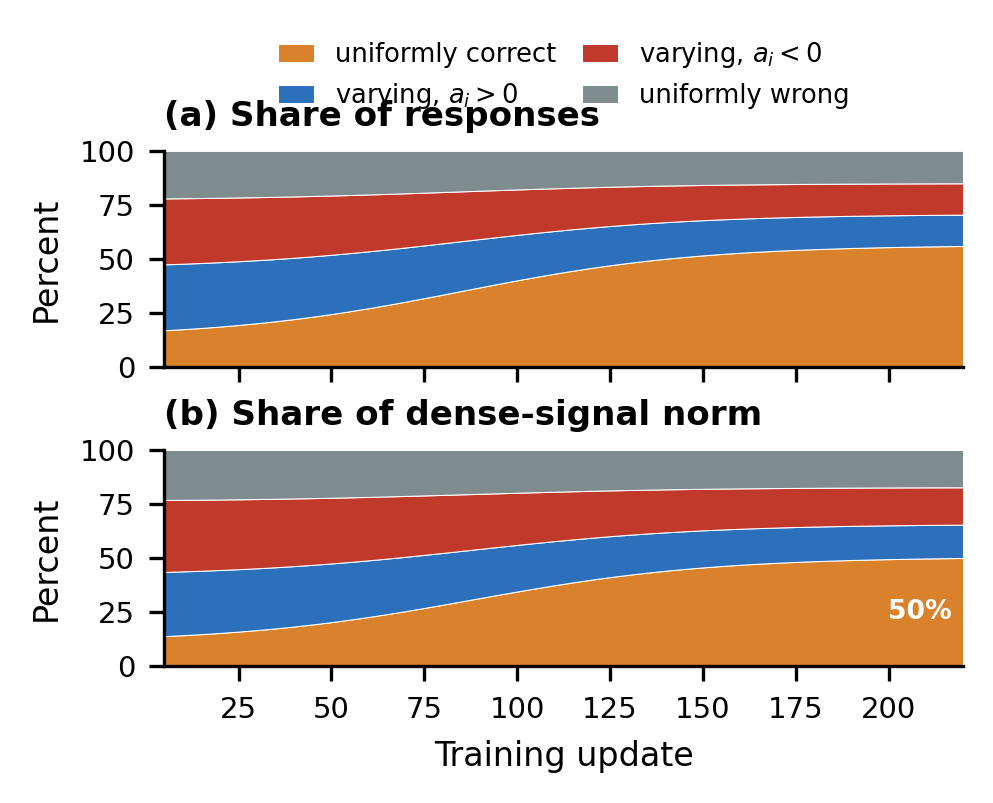}
\caption{Rollout-state frequency (top) against dense-signal allocation (bottom)
for the diagnostic run. Outcome-varying responses are the majority early and
become the minority, and the dense signal follows: the already-solved state grows
from $14\%$ to $50\%$ of the realized signal norm without any term in the
objective choosing it. The two panels are close but not equal---at the final diagnostic checkpoint
that state is $56\%$ of responses and $50\%$ of the signal, because it is the
least enriched per token---so the growth is driven by exposure rather than by
gradient magnitude, which is exactly what a token-mean aggregation makes
unavoidable.}
\label{fig:response-states}
\end{figure}

Figures~\ref{fig:gates}--\ref{fig:response-states} provide the extended views
summarized in Appendices~\ref{app:saturation}\ and~\ref{sec:sat-budget}
and in Section~\ref{sec:realloc}.

\paragraph{Sibling-teacher variation.}
For each of $96$ prompt clusters we construct up to $8$ alternative
verifier-valid sibling teachers by varying which successful sibling response
enters the feedback context, and measure pairwise Jensen--Shannon divergence
between the resulting teacher distributions at matched positions. Divergence
among these equally valid teachers is $+0.135$ JSD higher at high-entropy than
at low-entropy positions (95\% CI $[0.078,0.184]$). The teacher target is thus
underdetermined by verifier validity precisely where the probe finds imitation
consequential.

\section{Supplementary Sensitivity and Additional Ablations}\label{app:sensitivity}

\begin{table}[tb]
\centering
\small
\setlength{\tabcolsep}{4pt}
\begin{tabular}{lcc}
\toprule
Variant & 1.7B & 8B \\
\midrule
SAFER (supplementary reference) & 69.4 & 80.2 \\
\midrule
\multicolumn{3}{l}{\textit{Token-level factor}}\\
\quad policy entropy instead of teacher entropy & 67.9 & 77.0 \\
\quad teacher confidence alone, no agreement term & 68.1 & 77.3 \\
\quad teacher--student divergence instead of the product & 69.1 & 79.6 \\
\quad hard top-$\rho$ mask on the same score, $\rho=0.2$ & 67.4 & 76.1 \\
\quad hard top-$\rho$ mask on the same score, $\rho=0.5$ & 67.8 & 76.9 \\
\quad two-sided gate, also attenuating $h_{i,t}>2$ & 69.5 & 80.4 \\
\midrule
\multicolumn{3}{l}{\textit{Response-level factor}}\\
\quad group term only ($r_i\equiv\tfrac12$) & 68.6 & 78.5 \\
\quad sibling term only ($\nu_j\equiv1$) & 68.0 & 77.3 \\
\quad sibling term with reversed sign & 66.9 & 75.0 \\
\quad hard routing: drop responses from solved groups & 67.1 & 75.4 \\
\quad no positive floor ($w_{\min}=0$) & 67.5 & 76.2 \\
\bottomrule
\end{tabular}
\caption{Design ablations under the supplementary protocol at
the smallest and largest scale. The reference row is the corresponding SAFER control.
At 1.7B, scoring a position by certainty and agreement together rather than by
certainty alone is worth $1.3$ points and reading the teacher rather than the
policy is worth $1.5$; soft reallocation beats hard top-$\rho$ masking on the
identical score by $2.0$ points at the standard $\rho=0.2$; and the group term is
worth $1.4$ points over a per-response transform applied unconditionally. Every
effect roughly doubles at 8B, in the same proportion as the total margin, and no
variant falls below uniform allocation at either scale, so these are the costs of
a worse allocation and not of allocating at all---though the worst of them, the
reversed sibling sign, is only $0.3$ points above uniform allocation at 1.7B.
Variants reuse the same three seed identifiers as the supplementary reference run; because
per-seed ablation differences are not reported here, the small gaps should be
read descriptively rather than as independently significant.}
\label{tab:design}
\end{table}

\begin{table}[tb]
\centering
\small
\setlength{\tabcolsep}{5pt}
\begin{tabular}{lcccc}
\toprule
Swept value & \multicolumn{4}{c}{Science Avg.} \\
\midrule
$\tau_H$ & 0.02 & 0.05 & 0.10 & 0.20 \\
         & 67.6 & \textbf{69.4} & 69.1 & 68.2 \\
\midrule
$s_H$ & 0.005 & 0.01 & 0.05 & 0.10 \\
         & 69.2 & \textbf{69.4} & 69.0 & 68.3 \\
\midrule
$\lambda$ & 0.25 & 0.50 & 0.75 & 0.90 \\
         & 67.2 & 68.6 & \textbf{69.4} & 68.5 \\
\midrule
$w_{\min}$ & 0.00 & 0.10 & 0.20 & 0.40 \\
         & 67.5 & 68.9 & \textbf{69.4} & 68.7 \\
\midrule
$T_a$ & 0.50 & 1.00 & 2.00 & 4.00 \\
         & 68.8 & \textbf{69.4} & 69.0 & 68.4 \\
\bottomrule
\end{tabular}
\caption{One-at-a-time sensitivity under the supplementary Qwen3-1.7B
protocol, all four domains
averaged. Every setting exceeds the uniform-allocation baseline of $66.6$; the
central half of each range stays within $0.8$ points of the supplementary reference
configuration.}
\label{tab:sensitivity}
\end{table}

\begin{table}[tb]
\centering
\small
\setlength{\tabcolsep}{2.8pt}
\begin{tabular}{lccccc}
\toprule
& GSM8K & MATH-500 & GPQA-D & MMLU-Pro & Avg \\
\midrule
\multicolumn{6}{l}{\textit{Qwen3-1.7B}}\\
\quad Base   & 62.4 & 38.1 & 24.7 & 41.6 & 41.7 \\
\quad GRPO   & 68.2 & 42.0 & 26.8 & 42.9 & 45.0 \\
\quad SDPO   & 69.5 & 43.4 & 27.9 & 42.1 & 45.7 \\
\quad SAFER  & \textbf{72.6} & \textbf{46.4} & \textbf{29.7} & \textbf{43.6} & \textbf{48.1} \\
\midrule
\multicolumn{6}{l}{\textit{Qwen3-8B}}\\
\quad Base   & 82.1 & 54.6 & 34.2 & 56.8 & 56.9 \\
\quad GRPO   & 86.4 & 59.2 & 37.1 & 57.6 & 60.1 \\
\quad SDPO   & 87.2 & 60.4 & 38.0 & 56.4 & 60.5 \\
\quad SAFER  & \textbf{90.6} & \textbf{65.8} & \textbf{42.4} & \textbf{59.2} & \textbf{64.5} \\
\bottomrule
\end{tabular}
\caption{Held-out evaluation of final checkpoints trained on the union of the four
science domains, on GSM8K \citep{cobbe2021gsm8k}, the MATH-500 subset
\citep{hendrycks2021math,lightman2023letsverify}, GPQA-Diamond
\citep{rein2024gpqa} and MMLU-Pro \citep{wang2024mmlupro}. SAFER improves on
every benchmark at both scales. The MMLU-Pro
column is the diagnostic one: SDPO ends $0.5$ and $-0.4$ points relative to its
base model while SAFER ends $2.0$ and $2.4$ points above it, so reallocating away
from saturated positions also reduces the narrowing toward the training
distribution that dense self-distillation otherwise induces. These are the only
runs in the paper trained on the union of the four domains, at the same budget and
settings as the per-domain runs; every other table trains one domain at a time.}
\label{tab:transfer}
\end{table}

Table~\ref{tab:design} reports the design ablations summarized in
Appendix~\ref{sec:design}, Table~\ref{tab:sensitivity} the one-at-a-time
sensitivity sweeps, and Table~\ref{tab:transfer} the held-out transfer
evaluation of Appendix~\ref{sec:transfer}.

Each sensitivity sweep varies one constant with the others held at their
reported values. Because the constants were chosen using this validation signal,
the sweep characterizes the local response surface rather than providing an
independent validation of the selected setting. Across the tested ranges, every one of the $20$
settings exceeds uniform allocation; the two settings with the largest decreases are
the ones that switch a mechanism off rather than mis-set it---$\lambda=0.25$,
which nearly removes the attenuation, at $2.2$ points, and $w_{\min}=0$, which
removes the positive floor, at $1.9$. Among the constants that only reposition a
gate, $\tau_H$ matters most at $1.8$ points, which is expected since it locates
the collapsed region, and its useful range spans a factor of four. $T_a$ and
$s_H$ matter least, at $1.0$ and $1.1$; the latter is the point made in
Section~\ref{sec:token}, that what the gate needs is to identify the collapsed
region and keep a floor under it rather than any particular transition width.

\section{Supplementary Robustness of the Design}\label{app:robust}

\begin{table}[tb]
\centering
\small
\setlength{\tabcolsep}{4pt}
\begin{tabular}{lc}
\toprule
Variant & Science Avg. \\
\midrule
reverse KL, $K=64$ (supplementary reference) & 69.4 \\
forward KL & 68.9 \\
Jensen--Shannon & 69.1 \\
$K=32$ & 69.0 \\
$K=128$ & 69.5 \\
$K=64$, entropy without the tail term & 68.4 \\
32 prompts per update & 68.8 \\
128 prompts per update & 69.6 \\
$\bar q$ from an EMA across updates ($0.9$) & 69.3 \\
weights not detached from the gradient & 66.2 \\
\bottomrule
\end{tabular}
\caption{Supplementary Qwen3-1.7B science average under changes to the parts of the
implementation SAFER touches. The divergence family, the top-$K$ truncation and
the batch size all leave the result within $0.6$ points. Two rows are
informative rather than reassuring. Computing teacher entropy on the truncated
top-$K$ distribution without the tail term costs $1.0$ point, because the tail
carries most of the remaining mass exactly at the diffuse positions the gate is
meant to protect; we therefore always include it. And treating $w_{i,t}$ as
differentiable rather than as a constant costs $3.2$ points and destabilizes
training, because the objective then rewards lowering $q_{i,t}$ instead of
lowering $D_{i,t}$.}
\label{tab:robustness}
\end{table}

\begin{table}[tb]
\centering
\footnotesize
\setlength{\tabcolsep}{2pt}
\begin{tabular}{@{}p{0.46\columnwidth}cccc@{}}
\toprule
Feedback template & $\bar h_T$ & SDPO & SAFER & $\Delta$ \\
\midrule
environment output only & 0.40 & 71.4 & 76.8 & $+5.4$ \\
output $+$ sibling (supplementary reference) & 0.37 & 74.3 & 80.2 & $+5.9$ \\
output $+$ sibling $+$ own attempt & 0.23 & 70.2 & 76.7 & $+6.5$ \\
successful sibling only & 0.07 & 68.9 & 76.1 & $+7.2$ \\
\bottomrule
\end{tabular}
\caption{Supplementary Qwen3-8B science average across the four feedback templates
ablated by \citet[Table 6, arXiv v1]{hubotter2026sdpov1}, with $\bar h_T$ the average teacher entropy
they report for each. SAFER's gain is monotone in teacher collapse: it is
smallest for the template whose teacher stays diffuse and largest for the
template whose teacher collapses to $0.07$ nats, the configuration those authors
recommend avoiding. The rank correlation between gain and negative teacher
entropy is $\rho=1.00$ (exact one-sided $p=0.042$). This is the motivating
observation of Section~\ref{sec:intro} turned into a controlled experiment: the
variable that determined which template to pick also determines how much is
gained by acting on it locally.}
\label{tab:feedback}
\end{table}

\begin{table}[tb]
\centering
\small
\setlength{\tabcolsep}{5pt}
\begin{tabular}{lcc}
\toprule
Domain & Collapsed:uncertain & SAFER $-$ SDPO \\
\midrule
Chemistry & 178:1 & $+6.0$ \\
Physics & 152:1 & $+4.8$ \\
Biology & 214:1 & $+9.6$ \\
Materials & 119:1 & $+3.2$ \\
\midrule
Mean / aggregate & 166:1 & $+5.9$ \\
\bottomrule
\end{tabular}
\caption{Saturation measured separately in each domain under the supplementary
Qwen3-8B protocol, against the per-domain gain from the same protocol. The ordering matches ($\rho=1.00$,
exact one-sided $p=0.042$, which is the floor of the test at $n=4$): Biology, the
domain with the longest responses and the most collapsed support, gains the most
and Materials the least. The per-domain mean equals the aggregate ratio quoted in
Table~\ref{tab:scaling}, so the aggregate is not driven by one domain. This
ordering is also the exact inverse of the base checkpoint's per-domain accuracy,
so with four domains it cannot be separated from headroom; we report it as a
check that the aggregate is not one domain's artifact, not as evidence that
collapse rather than headroom is what the gain tracks.}
\label{tab:persat}
\end{table}

\begin{table}[tb]
\centering
\footnotesize
\setlength{\tabcolsep}{2pt}
\begin{tabular}{@{}p{0.34\columnwidth}ccc@{}}
\toprule
Position in response & $h<0.01$ & $0.01\!-\!0.25$ & $h\ge0.25$ \\
\midrule
first third & $+0.4$ & $+2.6$ & $+7.6$ \\
middle third & $+0.3$ & $+2.1$ & $+6.1$ \\
final third & $+0.2$ & $+1.3$ & $+3.7$ \\
\bottomrule
\end{tabular}
\caption{Forced-continuation effect (points) by relative position in the response
crossed with teacher entropy. The entropy effect could in principle be a proxy
for position, since diffuse teachers are more common early in a response. It is
not: the effect is monotone in entropy within all three thirds, and it remains
$3.5$ points wide in the final third where formatting tokens are densest.
Position changes the magnitude but never erases that ordering: the largest
first-to-final-third change is $3.9$ points in the high-entropy bin, in the
expected direction because an early intervention has more remaining tokens over
which to matter.}
\label{tab:probepos}
\end{table}

\begin{table}[tb]
\centering
\small
\setlength{\tabcolsep}{5pt}
\begin{tabular}{lccc}
\toprule
& Validation & Test & $\Delta$ \\
\midrule
GRPO & 70.6 & 69.4 & $-1.2$ \\
SDPO & 74.3 & 73.1 & $-1.2$ \\
SAFER & 80.2 & \textbf{78.8} & $-1.4$ \\
\bottomrule
\end{tabular}
\caption{Qwen3-8B accuracy on a held-out test split disjoint from the validation
split used to select the peak checkpoint. Peak-within-budget selects on
validation, so the validation column is optimistically biased; the test column is
not. All methods lose between $1.2$ and $1.4$ points and the ordering is
unchanged under the supplementary protocol, so the ranking is not an artifact
of validation-only selection.}
\label{tab:testsplit}
\end{table}

Tables~\ref{tab:robustness}--\ref{tab:testsplit} address, in order: whether the
result depends on implementation choices inside the dense branch, whether it
depends on the feedback template, whether the saturation measurement generalizes
across domains, whether the probe's entropy effect is confounded with position,
and whether peak-within-budget selection inflates the comparison.

\paragraph{Baseline tuning.}
Every baseline receives the same hyperparameter search as SAFER: learning rate in
$\{5\times10^{-7}, 1\times10^{-6}, 2\times10^{-6}\}$, prompts per update in
$\{32, 64, 128\}$, and for the dense methods the coefficient sweep of
Table~\ref{tab:allocation}. We report the best configuration per method,
selected on validation at the final supplementary reference checkpoint and applied
to all domains and scales under that protocol.
SAFER's five constants were chosen once on Qwen3-1.7B Materials and never
re-tuned across the remaining domains and scales, while the same search protocol
is applied to each baseline.

\section{Supplementary Per-Seed Results}\label{app:seeds}

\begin{table}[tb]
\centering
\small
\setlength{\tabcolsep}{4pt}
\begin{tabular}{lcccc}
\toprule
& Seed 0 & Seed 1 & Seed 2 & Mean $\pm$ s.d. \\
\midrule
\multicolumn{5}{l}{\textit{Qwen3-1.7B, supplementary summary}}\\
\quad GRPO & 66.5 & 65.5 & 64.3 & $65.4\pm1.1$ \\
\quad SDPO & 68.0 & 66.6 & 65.1 & $66.6\pm1.5$ \\
\quad SAFER & 70.1 & 69.4 & 68.7 & $69.4\pm0.7$ \\
\midrule
\multicolumn{5}{l}{\textit{Qwen3-4B, supplementary summary}}\\
\quad GRPO & 69.2 & 68.1 & 67.0 & $68.1\pm1.1$ \\
\quad SDPO & 73.0 & 71.5 & 70.0 & $71.5\pm1.5$ \\
\quad SAFER & 76.3 & 75.6 & 74.9 & $75.6\pm0.7$ \\
\midrule
\multicolumn{5}{l}{\textit{Qwen3-8B, supplementary summary}}\\
\quad GRPO & 71.8 & 70.6 & 69.4 & $70.6\pm1.2$ \\
\quad SDPO & 75.9 & 74.3 & 72.7 & $74.3\pm1.6$ \\
\quad SAFER & 81.1 & 80.2 & 79.3 & $80.2\pm0.9$ \\
\bottomrule
\end{tabular}
\caption{Per-seed science average under the supplementary protocol. SAFER has
the smallest spread at every scale, and at 4B and 8B its worst seed exceeds the
best seed of every baseline under this protocol.}
\label{tab:seeds}
\end{table}

Table~\ref{tab:seeds} reports the per-seed science averages behind the supplementary
stability, ablation, and robustness summaries; it does not replace the
time-budgeted aggregates of Table~\ref{tab:main}. An exact two-sided Wilcoxon
signed-rank enumeration with midranks over the twelve domain-by-scale cells gives
$p=0.00049$ at the final supplementary checkpoint for SAFER--SDPO. SAFER
leads in all twelve cells, by $4.3$ points on average. Two caveats on the test
itself: the twelve cells share
three seeds and four model checkpoints, so they are not fully independent, and the
test speaks to the sign of the difference rather than to its size.

\section{Limitations and Broader Implications}\label{app:limitations}

The broader implication is that the allocation of dense supervision deserves
the same attention that teacher construction has received. Saturation is a
property of the optimization loop rather than of a particular teacher, so it
may arise more broadly when a model supervises itself on its own trajectories.
Our validation is confined to tasks with a programmatic verifier---science and
mathematics multiple choice, tool-call validity, and unit-tested code---at
$1.7$B to $8$B parameters, and our evidence on supervision value is
interventional at the token level rather than at the level of the gradient
itself. Extending both the measurements and the method to long-horizon agentic
settings, where feedback is richer and trajectories are far longer, is an
important direction for future work.

\end{document}